\documentclass{perceptron}

\usepackage{tabularx}
\usepackage{xltabular}
\usepackage{etoc}
\usepackage{float}
\usepackage{placeins}
\usepackage{annotate-equations}
\definecolor{eqInk}{HTML}{1E130E}
\definecolor{eqContext}{HTML}{675F5C}
\definecolor{eqOurs}{HTML}{F5820F}
\definecolor{eqShared}{HTML}{A78A46}
\definecolor{eqRouted}{HTML}{0F9B72}

\tikzset{annotate equations/text/.append style={text=eqInk}}
\makeatletter
\def\eqnside@below{below}
\def\eqnside@level{level}
\def\eqnside@beside{beside}
\def\eqnside@left{left}
\newcommand{\sideannotate}[5][3.5pt]{\begingroup
  \def\eqnside@vertical{#3}\def\eqnside@side{#2}\ifx\eqnside@side\eqnside@left
    \def\eqnside@x{west}\def\eqnside@near{east}\def\eqnside@gap{2pt}\def\eqnside@edge{0pt}\else
    \def\eqnside@x{east}\def\eqnside@near{west}\def\eqnside@gap{-2pt}\def\eqnside@edge{\textwidth-16pt}\fi
  \def\eqnside@centered{0}\def\eqnside@start{#4.\eqnside@term}\ifx\eqnside@vertical\eqnside@below
    \def\eqnside@term{south}\def\eqnside@rise{-#1}\def\eqnside@anchor{south \eqnside@x}\else\ifx\eqnside@vertical\eqnside@level
    \def\eqnside@term{north}\def\eqnside@rise{#1}\def\eqnside@anchor{\eqnside@x}\def\eqnside@centered{1}\else\ifx\eqnside@vertical\eqnside@beside
    \def\eqnside@term{\eqnside@x}\def\eqnside@rise{#1}\def\eqnside@anchor{\eqnside@x}\def\eqnside@centered{1}\def\eqnside@start{eqnside-bend}\else
    \def\eqnside@term{north}\def\eqnside@rise{#1}\def\eqnside@anchor{north \eqnside@x}\fi\fi\fi
  \begin{tikzpicture}[overlay,remember picture,>=stealth]
    \coordinate (eqnside-bend) at ($(#4.\eqnside@term)+(0,\eqnside@rise)$);
    \coordinate (eqnside-edge) at ([xshift=1in+\oddsidemargin+\hoffset+\eqnside@edge]current page.west);
    \node[annotate equations/text,inner xsep=0pt,inner ysep=1pt,anchor=\eqnside@anchor]
      (eqnside-label) at (eqnside-edge |- eqnside-bend) {#5\eqnannotationstrut};
    \if1\eqnside@centered
      \draw[<-,color=\usevalue{#4},annotate equations/arrow]
        (\eqnside@start) -- (eqnside-bend) -- ([xshift=\eqnside@gap]eqnside-label.\eqnside@near);
    \else
      \draw[<-,color=\usevalue{#4},annotate equations/arrow]
        (\eqnside@start) -- (eqnside-bend) -- (eqnside-edge |- eqnside-bend);
    \fi
  \end{tikzpicture}\endgroup}
\makeatother



\floatstyle{plain}
\newfloat{algorithm}{tbp}{loa}
\floatname{algorithm}{Algorithm}

\hypersetup{
  pdftitle={NuXS: Efficient Execution of Adaptive-Compute MoEs},
  pdfauthor={Philipp Guevorguian, Armen Aghajanyan, Akshat Shrivastava}
}
\title{\textls[-12]{NuXS: Efficient Execution of Adaptive-Compute MoEs}}
\author{Philipp Guevorguian \And Armen Aghajanyan \And Akshat Shrivastava}
\abstract{Mixture-of-experts (MoE) architectures decouple total model capacity from the number of active parameters and have become a standard way to scale transformers. Many recent open-weight MoEs undergo continued training to improve performance or adapt to downstream tasks. Standard top-$K$ routing assigns $K$ experts to every token, but growing evidence favors adaptive routing, which allocates computation according to the input. With adaptive routing, wall-time savings lag even further behind FLOP reductions than in standard MoEs. Existing MoE systems still schedule work for every routing slot, even when a token selects a zero-output null expert. We introduce (1) null-cycling, which converts pretrained MoEs to adaptive computation by initializing a single additional router row per layer; (2) null-aware training and inference kernels that process only real routes while preserving static shapes for CUDA Graph replay; and (3) null-aware expert parallelism that balances real routes across devices and excludes null assignments from communication. Compared with all-real top-$K$ routing, 50\% null assignments reduce MoE layer latency by 35.2\% in training at 32K tokens and by 34.1--39.6\% in FP8 and 39.3--43.6\% in BF16 when serving 16 or more tokens, against a FLOP ideal of 43.6\%. At sequence lengths of 4K tokens or more, our serving layers realize a median of 87--90\% of the FLOP-ideal null saving across 71 FP8 layer shapes (10 public models) and 91--95\% across 73 BF16 layer shapes (12 public models). On a 35B MoE at a 75\% null target, calibrated null-cycling reaches a next-token prediction (NTP) loss of 0.49 after 1,000 steps of continued training, against 0.90 for a zero-initialized null row; at a 50\% target, null routing matches continued top-8 training at 0.46 with about half the real routes. Our methods thus make adaptive computation practical for pretrained MoEs, turning the added sparsity into wall-time savings in training and serving.
}
\contact{research@perceptron.inc}
\code{https://github.com/perceptron-ai-inc/nuxs}

\begin{document}
\raggedbottom

\maketitle

\etocdepthtag.toc{mainmatter}
\section{Introduction}

Mixture-of-experts (MoE) increases model capacity without a proportional increase in computation; the method improves downstream performance \citep{clark2022unified,du2022glam} and underpins many recent open-source releases, including Mixtral, DeepSeek-V3 and Qwen3.5 \citep{jiang2024mixtral,deepseek2024v3,qwen2026qwen35}. Several costs specific to MoEs keep wall time from falling in proportion to FLOPs. Each expert that receives even one token loads all its weights. Small per-expert GEMMs have low arithmetic intensity, and load imbalance under expert parallelism forces devices to wait for the busiest one. Null experts are routing choices that output zero and run no computation, so the number of real experts can vary per token (Section~\ref{sec:dynamic-computation}). They improve model quality at matched expected FLOPs when introduced at the start of MoE training \citep{kilian2026composing}, cut the FLOPs of a fine-tuned Mixtral-8x7B by 15\% \citep{zeng2024adamoe}, and, as related zero-computation experts, run in the 560B-parameter LongCat-Flash \citep{longcat2025flash}. We propose adding null choices to a pretrained MoE and resuming training. This lets the model change how it allocates compute while reusing its trained experts.

In principle, reducing expert computation should make inference and training cheaper. However, null routing gives each expert fewer tokens on average. The resulting smaller GEMMs reuse each weight across fewer tokens, and padding the token count to a multiple of the tile size can consume a larger share of the work. Under expert parallelism, two devices can receive the same number of assignments yet perform very different amounts of computation if one receives more null assignments. Making adaptive methods practical for pretrained MoEs therefore requires two steps: converting these models to input-dependent compute while reusing their trained experts, and realizing the additional sparsity as wall-time savings.

To reduce memory traffic, SonicMoE fuses data movement into expert GEMMs \citep{guo2025sonicmoe}. To balance computation across devices, MoonEP dynamically replicates heavily loaded experts \citep{chen2026moonep}. To accommodate variable expert loads during CUDA Graph replay, Megatron Core keeps expert offsets on the GPU \citep{yan2026megatron}. These strategies address variation in expert loads, but null routing also changes the total number of real routes. NuXS (\textbf{Nu}ll E\textbf{x}pert \textbf{S}ystems) extends these strategies to exploit this additional sparsity. Our contributions are:

\begingroup
\setlength{\topsep}{0pt}
\setlength{\partopsep}{0pt}
\setlength{\parskip}{0pt}
\begin{enumerate}
    \item We convert pretrained MoEs to null routing with one added router row per layer, initialized so that training starts from a working model: data-free null-cycling derives the row from existing router weights, and calibrated null-cycling fits it to a target compute budget.
    \item We scale routing, expert computation, the backward pass and expert-parallel planning to each step's real routes rather than all $TK$ route slots.
    \item We extend inference serving with and without expert parallelism, so that alignment, expert kernels and communications skip
null assignments instead of spanning all $TK$ route slots.
\end{enumerate}
\endgroup

Null-cycling lets pretrained MoEs learn how much computation to allocate to each token. Null-aware execution turns the resulting sparsity into wall-time savings in training and inference.

\section{Background}
\label{sec:background}

\subsection{Dynamic Computation and Null Experts}
\label{sec:dynamic-computation}

\begin{figure}[tbp]
\centering
\captionsetup{belowskip=-8pt}
\includegraphics[width=\textwidth,
  alt={Each token has four slots. Real experts with scores above the shared null score fill slots first. The three example tokens run four, one and zero real experts, respectively.}]{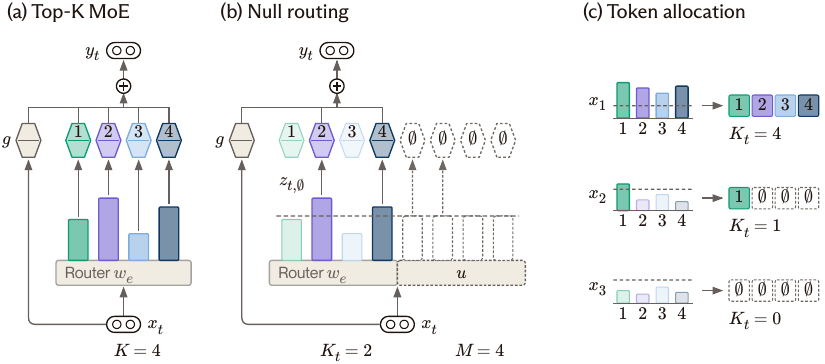}
\caption{Null routing \citep{kilian2026composing}. (a) Top-$K$ MoE. (b) Null routing: $M$ null choices (dashed) share the logit $z_{t,\varnothing}$ of the null row $u$. (c) Real routes per token, from all $K$ to none.}
\label{fig:null-routing}
\end{figure}

A standard top-$K$ MoE combines $K$ of $E$ routed experts with an optional shared expert $g$ ($g=0$ without one) \citep{shazeer2017outrageously,fedus2022switch}. For each token representation $x_t\in\mathbb R^d$, the router selects the $K$ largest logits $z_{t,e}=w_e^\top x_t$; with mixture weights $a_{t,e}$, the output is
\begin{equation}
y_t=\eqnmarkbox[eqShared]{mp-shared-output}{g(x_t)}+\eqnmarkbox[eqRouted]{mp-routed-output}{\sum_{e\in\mathcal S_t}a_{t,e}\,f_e(x_t)},\qquad \mathcal S_t\subseteq[E],\quad |\mathcal S_t|=K,
\sideannotate{left}{below}{mp-shared-output}{always executed}
\sideannotate{right}{level}{mp-routed-output}{selected expert output}
\setlength{\belowdisplayskip}{12pt}\setlength{\belowdisplayshortskip}{12pt}\label{eq:conditional}
\end{equation}
Null routing adds $M$ zero-output, no-compute \emph{null assignments} to the routing pool such that selection remains top-$K$ over $N=E+M$ choices, with $\mathcal S_t\subseteq[N]$. A selected real expert is a \emph{real route}, and each token retains $K_t=|\mathcal S_t\cap[E]|$ real routes. We use the formulation of \citet{kilian2026composing}: one learned \emph{null row} $u$ supplies the logit $z_{t,\varnothing}=u^\top x_t$ for all $M$ null choices, adding $d$ parameters per router. This shared logit competes with the real-expert logits, so the number of real experts varies with the input (Figure~\ref{fig:null-routing}).

Across $T$ tokens, the real-route count is $R=\sum_{t=1}^{T}K_t\le TK$ and the corresponding null fraction is $q=1-R/(TK)$. Thus, $TK$ counts available routing slots, whereas $R$ counts the routes that require expert computation. Training such models combines a next-token prediction (NTP) loss with load-balancing and router z-loss terms \citep{fedus2022switch,zoph2022stmoe}. To this end, global-batch balancing sets equal target selection shares for all $E+M$ choices, so the target null fraction is $M/(E+M)$ and $M$ controls the expected compute budget \citep{kilian2026composing}. Appendices~\ref{app:null-layer} and~\ref{app:null-learning} detail the balancing statistics and the null-row learning mechanism.

AdaMoE initializes separate null-router rows from real-expert rows \citep{zeng2024adamoe}. MoE++ combines zero, copy and constant experts \citep{jin2024moepp}, and LongCat-Flash uses zero-compute experts in a 560B-parameter MoE \citep{longcat2025flash}. Other methods vary the number of real experts without null choices, for example by applying thresholds to router scores \citep{huang2024harder,wang2025remoe}. Appendix~\ref{app:prior-null} compares these methods.

\subsection{Router Initialization for Model Conversion}
\label{sec:router-initialization}

Adding null choices to a pretrained MoE requires initializing a new router row alongside the trained real-expert rows. Its initial logits determine how many real experts execute for each token when training resumes. We group existing initializations by their goal (Table~\ref{tab:init-groups}).

\textbf{Symmetric} initializations draw new parameters from a zero-mean distribution or set them to zero, so neither direction nor choice is preferred a priori. Such approaches are standard when training from scratch \citep{shazeer2017outrageously} and in dense-to-MoE upcycling, where no prior routing distribution exists \citep{komatsuzaki2023sparse,nakamura2025drop}.

\textbf{Function-preserving} initializations make the converted model compute the source model's function at initialization \citep{chen2016net2net}. Upcycling achieves this exactly: every expert starts as a copy of the dense feed-forward network, so any mixture of them with weights that sum to one returns the dense output \citep{he2024upcycling}. Similarly, copying experts or router rows within a trained MoE approximates the original function  \citep{dwivedi2026expert,zeng2024adamoe}. Copying a real router row into a null row preserves the ranking of the real experts but can change how many of them run. A null row copied from $w_e$ ties with expert $e$, making that expert's logit the threshold against which the other real experts compete for selection.

\textbf{Target-fitted} initializations derive routing parameters from pretrained weights or representations \citep{zhang2022moefication,ran2025router}, or fit them on calibration data to predict expert suitability, output norm, or cluster membership \citep{hui2024upit,szatkowski2024d2dmoe,chu2026cluster}. D2DMoE also sets a compute level via score thresholds, but converts dense networks, not MoEs \citep{szatkowski2024d2dmoe}.

None of these methods initializes a trained MoE router to reach a specified computational load immediately when training resumes.

\subsection{Efficient Execution of Sparse Experts}
\label{sec:efficient-execution}

Grouped kernels sort real routes by expert, producing per-expert counts $n_e$, offsets $o_e$ and a gather permutation. Each projection then runs as a single grouped GEMM (Algorithm~\ref{alg:grouped}, Appendix~\ref{app:null-layer}). Useful FLOPs scale with $R$, but each expert's work rounds up to tiles of $b$ rows:
\par\vspace{1em}
\noindent\begin{minipage}{\linewidth}
\begin{equation}
R\le\widetilde R=\sum_{e=1}^{E}\eqnmarkbox[eqContext]{mp-rounded-expert-work}{b\left\lceil\frac{n_e}{b}\right\rceil}\le R+\eqnmarkbox[eqInk]{mp-padding-bound}{(b-1)E_+},
\label{eq:tiles}
\end{equation}
\annotate[yshift=0.5em]{above,left}{mp-rounded-expert-work}{tile-rounded work}
\annotate[yshift=0.5em]{above,right}{mp-padding-bound}{padding overhead}
\end{minipage}
\par
where $E_+$ counts experts that receive at least one route. Removing a route saves a tile only if $n_e$ crosses a tile boundary. Each nonempty expert must also read its weights at least once, so experts with few rows are memory-bound \citep{williams2009roofline,guo2025sonicmoe}.

SonicMoE schedules these tiles without explicitly padding the activation buffers. It fuses data movement and activation with expert GEMMs to reduce memory traffic per route \citep{guo2025sonicmoe,tan2024scattermoe}. Its backward pass keeps activation memory independent of expert granularity, but its router assumes $R=TK$ \citep{guo2025sonicmoe}.

CUDA Graph replay fixes buffer addresses, not the number of rows a kernel must process \citep{nvidia2026cudagraphs,pytorch2026cudagraphs}. Megatron Core keeps expert offsets on the GPU so grouped GEMMs can skip unused tiles without synchronizing with the host \citep{yan2026megatron}. Separate activation and quantization kernels may still traverse the full buffer capacity $R_{\max}$, and every captured kernel still launches.

Under expert parallelism (EP), $P$ devices split the experts, dispatch tokens to their selected experts and return the outputs for combination \citep{lepikhin2021gshard,zhao2025deepep}. The layer waits for the busiest device. With $L_s$ real routes on device $s$, load imbalance is $\rho=P\max_s L_s/\sum_s L_s$. MoonEP replicates busy experts on underloaded devices, planning replicas on the GPU each step without changing buffer shapes \citep{chen2026moonep}. Kimi K3 uses MoonEP to pretrain a 2.8T-parameter MoE \citep{kimi2026k3}. MoonEP sets both its balance target and receive capacity to $KT_s$ for $T_s$ local tokens, even if some slots are null.

A token's representation travels only once to each destination device, even if several selected experts run there. With $\mathcal D_t$ the destinations of token $t$ and $\beta$ bytes per element, the dispatch volume for real routes is
\par\vspace{1em}
\noindent\begin{minipage}{\linewidth}
\begin{equation}
V=\eqnmarkbox[eqContext]{mp-dispatch-vector-bytes}{\beta\,d}\eqnmarkbox[eqInk]{mp-dispatch-destinations}{\sum_{t=1}^{T}\lvert\mathcal D_t\rvert}
\le\beta\,d\,R.
\label{eq:transport}
\end{equation}
\annotate[yshift=0.5em]{above,left}{mp-dispatch-vector-bytes}{bytes per token vector}
\annotate[yshift=0.5em]{above,right}{mp-dispatch-destinations}{token--device copies}
\end{minipage}
\par
For serving, vLLM's \emph{alignment} step groups routes by expert and pads each group to a tile boundary \citep{kwon2023vllm}. Its expert-map path marks invalid expert IDs as $-1$ only after alignment. The GEMMs skip these experts, but their routes still occupy padded tiles, and separate activation, quantization and combination kernels can still traverse all $TK$ slots.

\paragraph{Training cost model.} We model each kernel's time as its launch cost plus the larger of its memory and compute times. For a single device, assuming one full weight read per memory-bound tile in the forward and input-gradient GEMMs, this reduces to (Appendix~\ref{app:cost-model})
\begin{equation}
\Delta_{\mathrm{train}}\approx\Delta_0(T)+\Delta_W\left[2\sum_{e=1}^{E}\left\lceil\frac{n_e}{b}\right\rceil+\max\left(E,\frac{R}{n^\star}\right)\right]+\frac{Q_{\mathrm{route}}}{\mathrm{BW}}.
\label{eq:train-time}
\end{equation}
Here $\Delta_0(T)$ collects route-independent costs, $\Delta_W$ is the time to read one expert's weights, and $Q_{\mathrm{route}}$ counts bytes of routed activations at bandwidth $\mathrm{BW}$. Null assignments reduce weight reads only when they eliminate whole tiles. The weight-gradient GEMMs write all $E$ gradients, even for empty experts. These writes dominate their cost below $n^\star=\beta I^\star/2$ rows per expert on average, where $I^\star$ is the device's roofline ridge point.

\section{Methods}
\label{sec:methods}
\subsection{Initialization via Null-Cycling}
\label{sec:conversion}

We convert a pretrained MoE by appending the null row $u$ (Section~\ref{sec:dynamic-computation}) to each layer's router. The real-router rows $w_e$, experts, and model backbone remain unchanged. During training the null row receives direct updates from auxiliary losses and weight decay, but not from the NTP loss (Appendix~\ref{app:null-learning}). We therefore initialize the null row either to keep nearly all routes real at the start of training or to target a specified compute budget.

\begin{figure}[tbp]
\centering
\includegraphics[width=\textwidth,
  alt={Moving the null score from the 90th to the 10th percentile increases the real route count from one to three. Calibration instead fits a single row to target scores for twelve tokens.}]{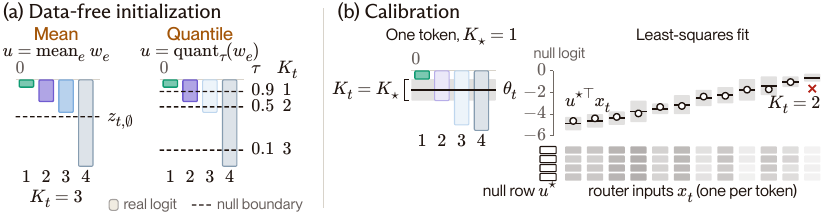}
\caption{Null-row initialization on synthetic logits ($E=4$, $K=3$, $M=2$). (a) Data-free mean (Eq.~\eqref{eq:mean-init}) and quantile initialization on one token. (b) Calibration (Eq.~\eqref{eq:calibrated-init}): the target $\theta_t$ on one token, and one row $u^\star$ fitted to 12 tokens by least squares.}
\label{fig:null-row-init}
\end{figure}

\paragraph{Data-free null-cycling.} We initialize the null row directly from the pretrained real-router rows (Figure~\ref{fig:null-row-init}a) by taking their average: \par\vspace{1em}
\noindent\begin{minipage}{\linewidth}
\begin{equation}
\eqnmarkbox[eqOurs]{mp-mean-null-row}{u=\frac1E\sum_{e=1}^{E}w_e}
\quad\Longrightarrow\quad
\eqnmarkbox[eqInk]{mp-mean-null-logit}{z_{t,\varnothing}=\frac1E\sum_{e=1}^{E}z_{t,e}}.
\label{eq:mean-init}
\end{equation}
\annotate[yshift=0.5em]{above,left}{mp-mean-null-row}{data-free null row}
\annotate[yshift=0.5em]{above,right}{mp-mean-null-logit}{mean inherited logit}
\end{minipage}
\par
Since ties go to real experts (real-wins-ties selection), a token then keeps all $K$ real routes as long as its $K$-th largest real logit is at least the average of its real logits. When this holds across tokens and the original router uses the same selected-real normalization, this conversion preserves the routed function of the original model. We observe this condition in our continuation experiments (Section~\ref{exp:initialization}).

Quantile initialization sets each coordinate of $u$ to the $\tau$-quantile of that coordinate across the real rows $w_e$. The median ($\tau=0.5$) is less sensitive to outliers than the mean. We can tune $\tau$ toward a desired initial compute budget, but it does not directly set the number of real routes. Increasing $\tau$ raises each coordinate of $u$. Because some coordinates of $x_t$ can be negative, it does not necessarily raise the null logit $u^\top x_t$.

\paragraph{Calibrated null-cycling.} Rather than using weight-space statistics, calibrated null-cycling fits $u$ to per-token thresholds that yield $K_\star$ real routes (Figure~\ref{fig:null-row-init}b). We choose $K_\star$ to approximate the real-route budget encouraged by load balancing. We run a forward pass over training samples, recording each layer's router inputs. For each recorded token, we take the midpoint $\theta_t$ between its $K_\star$-th and $(K_\star+1)$-th largest real logits, $z_{t,(K_\star)}$ and $z_{t,(K_\star+1)}$. If these logits differ and $M\ge K-K_\star$, a null logit of $\theta_t$ leaves exactly $K_\star$ real routes. We then fit $u$ by least squares so that $u^\top x_t$ matches these midpoints ($1\le K_\star<E$):
\begin{equation}
\begin{aligned}
\theta_t&=\eqnmarkbox[eqInk]{mp-calibration-midpoint}{\tfrac12\bigl(z_{t,(K_\star)}+z_{t,(K_\star+1)}\bigr)},\\
u^\star&=\eqnmarkbox[eqOurs]{mp-calibration-row-fit}{\arg\min_v\sum_t\bigl(v^\top x_t-\theta_t\bigr)^2},\qquad u\leftarrow u^\star.
\end{aligned}
\sideannotate[5pt]{right}{beside}{mp-calibration-midpoint}{midpoint of adjacent logits}
\sideannotate{right}{below}{mp-calibration-row-fit}{fit one shared null row}
\label{eq:calibrated-init}
\end{equation}

We choose the midpoint to maximize distance from adjacent logits. Appendix~\ref{app:calibration} explains the sufficient margin condition, tie behavior and endpoint limitations.

\subsection{Real-Route Training Execution}
\label{sec:training-execution}

We pack the $R$ real routes into a fixed capacity of $R_{\max}=TK$ rows without tile padding. Our kernels use the device-resident counts of Section~\ref{sec:efficient-execution} to process only tiles containing real routes. This \emph{real-row constraint} also governs serving; if an external consumer reads every row, the producer sets null rows to zero. Table~\ref{tab:optimizations} lists the changes and Algorithm~\ref{alg:null-layer} gives the full layer description.

\subsubsection{Fused Routing and Real-Route Metadata}
\label{sec:fused-routing-training}

\begin{figure}[tbp]
\centering
\includegraphics[width=\textwidth,
  alt={One null column replaces four in the router and balancing statistics. Of eight route slots, only five enter the expert buffers. The planning target falls from two routes per GPU to 1.25.}]{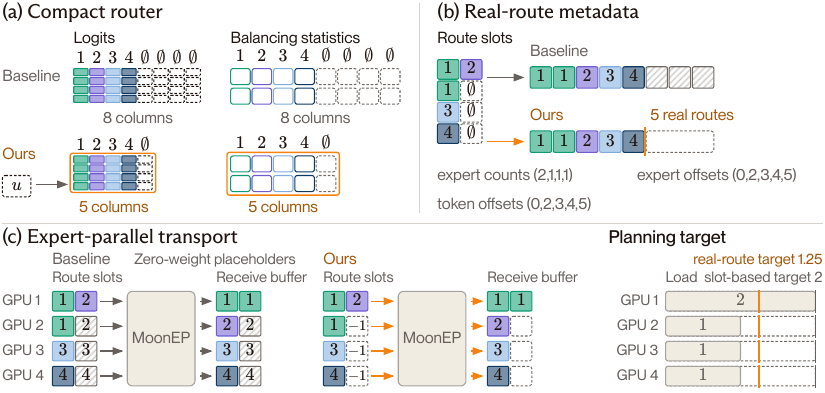}
\caption{Training execution under null routing. (a) Compact router with $E+1$ logits and balancing statistics (Eq.~\eqref{eq:compact-balance}). (b) Real-route metadata within the static capacity. (c) Expert-parallel transport without null assignments, and the slot-based and real-route replication targets.}
\label{fig:null-training}
\end{figure}

\paragraph{Selection without null copies.} Because all $M$ null choices share one logit, top-$K$ over $E+M$ choices needs only the $K$ largest real logits and $z_{t,\varnothing}$. The router GEMM computes the $E$ real logits and $z_{t,\varnothing}$ together, as one additional output row. We implement a tiled router kernel that walks the $K$ largest real logits once in descending order and fills each of the $K$ slots with the next real candidate if its logit is at least $z_{t,\varnothing}$ or all $M$ null choices have been used, and with a null choice otherwise (steps 1--3). We ensure our kernel never expands the null logit into $M$ copies, so selection cost stays independent of $M$ (Figure~\ref{fig:null-training}a). The same kernel also computes the mixture weights over selected real logits, the $E+1$ probability columns, their log-normalizer for the auxiliary losses, and the per-expert route counts during the walk (steps 4--6). Because all null choices share one router row, one null probability column and one total null count suffice to compute the balancing loss of \citet{kilian2026composing} exactly, and we never materialize the $M$ null columns (Appendix~\ref{app:null-layer}).

\paragraph{Metadata for a varying $R$.} $R$ can change every step, so we build its layout on device. The prefix sums $o_e$ of the per-expert route counts $n_e$ place each expert's real routes contiguously in the first $R=o_{E+1}$ buffer rows, and our token offsets $\omega_t$, with $\omega_{t+1}-\omega_t=K_t$, locate each token's real routes. Our kernels read this metadata on device, so no allocation depends on $R$ and we can keep static shapes to support compilation and CUDA Graph replay (Figure~\ref{fig:null-training}b; Appendix~\ref{app:null-layer}). We set router and metadata tile sizes from the token count $T$, so that each call launches a similar number of thread blocks at any batch size. In our gathered expert GEMMs, mostly empty tiles load only their valid rows instead of repeatedly loading one placeholder row, which would make many thread blocks contend for the same cache lines (Appendix~\ref{app:training-fusions}).

\subsubsection{Backward Without Dense Score Traffic}
\label{sec:backward-work}

 \paragraph{Compact score-gradient fusion.} Our router-gradient kernel reads each token's routing-weight gradients from the compact list of $R$ real routes instead of a dense $T\times K$ copy whose null slots hold zeros (Appendix~\ref{app:training-fusions}).

\paragraph{Single-survivor shortcut.} Furthermore, with null routing, a token may have a single real route in a layer. The selected-real softmax gives $a_{t,e}=1$ regardless of the logits. The routing derivative is therefore zero. We identify these tokens by reading $K_t$ from $\omega$ and skip both the router-gradient read and the vector--Jacobian product (step 18).

\subsubsection{Expert-Parallel Training}
\label{sec:ep-training}

We exclude null assignments from MoonEP's dispatch, sending neither activations nor routing weights for them (Eq.~\eqref{eq:transport}). Each receiving device builds the real-route metadata of Section~\ref{sec:fused-routing-training} and runs the expert kernels.

\paragraph{Planning on real routes.} We replace MoonEP's $KT_s$ target (Section~\ref{sec:efficient-execution}) with $R_{\mathrm{EP}}/P$, where $R_{\mathrm{EP}}=\sum_sL_s$ counts real routes across the expert-parallel group. The planner computes this mean on-device from the per-expert counts it already gathered. Our training batches give every device the same token count $T_s$, so the replication target is $\max_sL_s\approx R_{\mathrm{EP}}/P$, or $\rho\approx1$. Figure~\ref{fig:null-training}c and Appendix~\ref{app:ep-training} contrast this with the slot-based target, which can leave real routes unbalanced.

\subsection{Real-Route Inference}
\label{sec:inference-fusion}

We extend the real-row constraint to vLLM's serving path (Section~\ref{sec:efficient-execution}), from routing and alignment through activation, quantization and output combination. The selection of Section~\ref{sec:fused-routing-training} runs as a single Triton kernel \citep{tillet2019triton} over the $E$ real logits and $z_{t,\varnothing}$.

\subsubsection{Routing and Alignment}
\label{sec:fused-routing-inference}

We encode null assignments as $-1$ \emph{before} alignment in vLLM \citep{kwon2023vllm}. This removes them from the sorted schedule, so the padded count $\widetilde R$ in Eq.~\eqref{eq:tiles} covers real routes only. Our expert and activation kernels process only these $\widetilde R$ rows. In contrast, the zero-expert reference aligns and computes placeholder rows like real ones (Figure~\ref{fig:alignment}, Appendix~\ref{app:inference-fusions}).

We validate routes in the activation and combine kernels before loading intermediate rows. For BF16 decode, we fuse SiLU gating into the first projection and output combination into the second to remove intermediate passes. Our null-aware producer fuses activation gating with quantization for real routes in a single kernel when FP8 needs power-of-two scales.

Finally, for decode batches of at most 8 tokens, one kernel performs alignment and places null assignments in a predetermined slot in the buffer. Appendix~\ref{app:inference-fusions} specifies the fusions, generic serving changes and batch sizes and precisions where they apply.

\subsubsection{Expert-Parallel Serving}
\label{sec:ep-inference}

The source device routes each token and computes mixture weights. Neither of our vLLM backends dispatches null assignments. With DeepEP \citep{kwon2023vllm,zhao2025deepep}, activation, quantization and expert GEMMs cover only received rows. With DeepGEMM's MegaMoE \citep{zhao2025deepgemm}, each device quantizes its local token slice before dispatch. Appendix~\ref{app:ep-serving} describes both adapters.

\section{Experiments}
\label{exp:experiments-draft}

We ask whether continued training starts from a working model after null-row initialization, how close our training and serving layers come to the FLOP ideal, and what bounds the gain in the full model.

\subsection{Initialization}
\label{exp:initialization}

We track how the allocation of real routes changes over 1,000 steps of continued training for each initialization of the null row $u$. Within each cohort, only the initialization varies. The two cohorts differ only in the number of null choices, with $M=256$ ($q_\star=0.5$) in one and $M=768$ ($q_\star=0.75$) in the other.

\paragraph{Starting real beats starting null.}
With $q_\star=0.5$, mean and median initialization both start with nearly all-real routing and, over the last 100 steps, average about 4.12 real routes and an NTP loss of 0.458 (Table~\ref{tab:init-results}). By contrast, a baseline with random router initialization starts virtually all-null and recovers the route count later in training. Its loss at the end of training, however, is higher than that of any of the null-cycling approaches. Calibrated null-cycling with $K_\star=6$ starts between these extremes, at about 5.22 real routes, and ends with 4.08 real routes and an NTP loss of 0.470. All three null-cycling initializations reach a lower late loss than the random baseline, demonstrating that methodical initialization is critical to enabling input-dependency in pretrained MoE models.

\paragraph{Data-derived null-cycling targets arbitrary fractions and achieves the lowest loss.}
To test targeting an arbitrary fraction, we run a sweep at $q_\star=0.75$, which corresponds to calibration with $K_\star=2$. We compare calibrated null-cycling with the zero baseline and quantile null-cycling at $\tau=0$, scaling the quantile row by 0.5 or 4 (Table~\ref{exp:initialization-results}). The zero-initialized baseline stays above 99\% null assignments until about step 390 and reaches a higher terminal loss. The $\times4$ run starts almost all-real; its loss ends 4.61\% above calibration with 11.67\% more real routes. Finally, the data-calibrated null-cycling run reaches the lowest terminal loss and remains closest to the computation budget throughout training. These results suggest that calibrated null-cycling benefits the model beyond the effect of training more expert parameters when fewer routes are null. One possible explanation is how the router distributes compute across layers. Figure~\ref{exp:allocation-across-layers} shows how the allocations evolve during training.

\begin{figure}[tbp]
\centering
\includegraphics[width=\textwidth,
  alt={Calibration starts near 75 percent null assignments, while scaling the minimum by four starts near zero. Both finish near 0.5 NTP loss, well below the zero baseline.}]{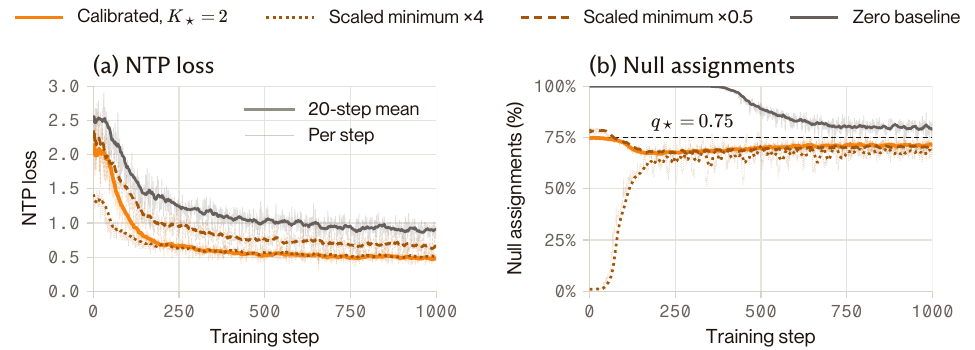}
\caption{Training with $M=768$ ($q_\star=0.75$) under four initializations of $u$. (a) NTP loss. (b) Null fraction $q$.}
\label{exp:initialization-strategies}
\end{figure}

\subsection{Training}
\label{exp:training}

\begin{figure}[tbp]
\centering
\includegraphics[width=\textwidth,
  alt={Skipping null rows gives the largest single latency reduction in each panel. At 16K tokens, the final layer saves 42.7 percent in BF16 training and 54.1 percent in FP8 serving versus the zero-expert reference.}]{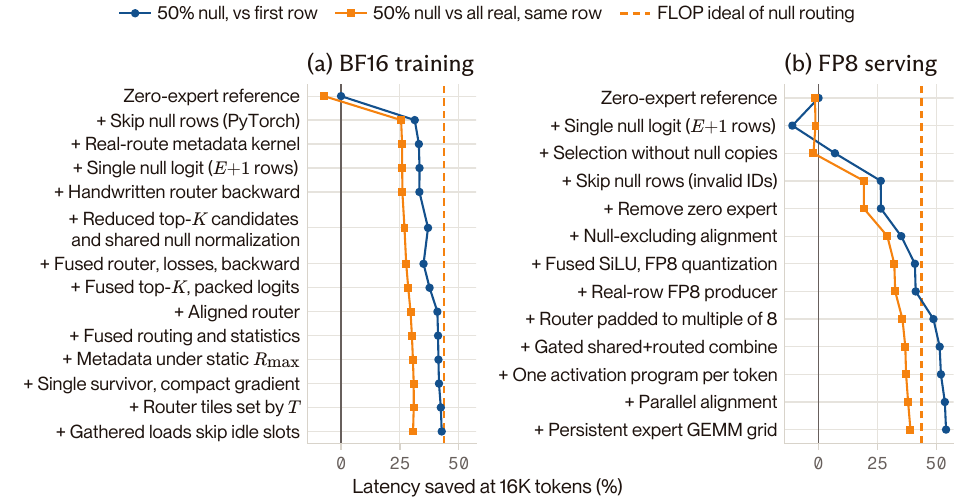}
\caption{Layer-level ablation of our optimizations: (a) BF16 training (including forward, shared expert, losses and backward); (b) FP8 inference. Each row adds one change, starting from a zero-expert reference that computes all $E+M$ logits and runs null assignments. Circles give the latency saved with 50\% null assignments relative to the first row; squares give it relative to all real routes on the same code. The FLOP ideal applies to relative measurements only and assumes the compact $E+1$ router (Table~\ref{tab:ablation-payoff}).}
\label{exp:ablation}
\end{figure}

\paragraph{Overall and null-realized latency improvements.}
We time a complete BF16 MoE layer to measure how our optimizations affect latency. The timing includes the routed and shared experts, auxiliary losses and the backward pass. We compare these measurements against three baselines: all real routes with the same implementation; a zero-expert reference that runs null assignments on a zero-weight expert; and a null-aware SonicMoE baseline. Against all real routes, the FLOP ideal is the share of layer FLOPs that 50\% null assignments remove. With all optimizations (Table~\ref{tab:optimizations}), 50\% null assignments reduce layer time relative to all-real routing by 30.6\% at 16K tokens and 35.2\% at 32K tokens, against a FLOP ideal of 43.6\%. Figure~\ref{exp:ablation}a  shows the effects of adding these optimizations one at a time: at 16K tokens with 50\% null assignments, the optimizations in the null-aware baseline lower layer latency by 40.9\% from the zero-expert reference (Appendix~\ref{app:foundation-ablations}). Our optimizations increase the latency savings from null routing within a given implementation and reduce overall latency relative to the baseline implementation.

\begin{figure}[tbp]
\centering
\includegraphics[width=\textwidth,
  alt={Cost per active expert stays nearly flat until about 180 rows, then rises. The model tracks a dip in savings: removing rows saves little unless it empties an expert or eliminates whole blocks.}]{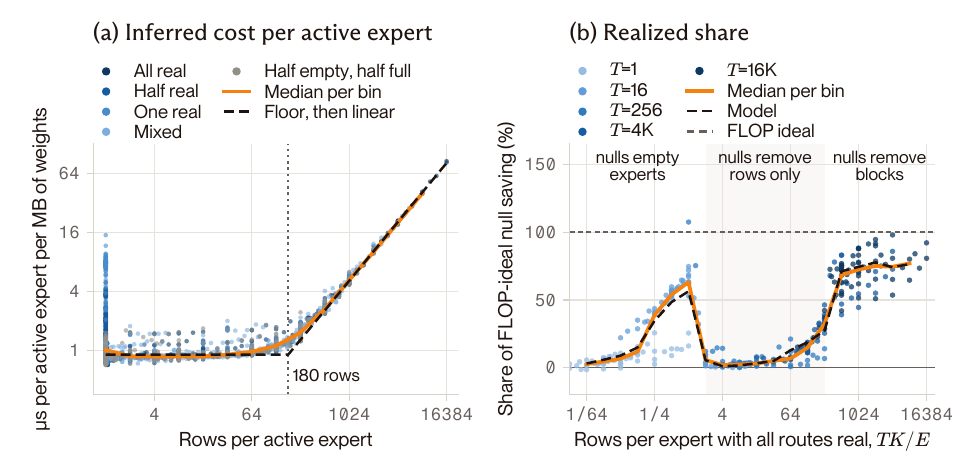}
\caption{Null saving of our training layer (forward, losses and backward) across the qualified shapes of the sweep. (a) Inferred cost per active expert against the mean rows per active expert (Appendix~\ref{app:shape-sweep}). The dashed line joins the median floor (2--64 rows) with a line through the points from 1,024 rows. (b) Share of the FLOP-ideal null saving realized with 50\% null assignments ($K\ge2$) against $TK/E$, with the median per power-of-two bin (orange) and the unfitted kernel-level model of Appendix~\ref{app:shape-sweep} (dashed). In the shaded region, null assignments reduce the number of rows without reducing the number of blocks.}
\label{fig:sweep-training}
\end{figure}

\paragraph{Generality across layer shapes.}
We measure our optimized implementation on 66 layer shapes with $K\ge2$. For each shape and token count, the realized share is the latency saving from 50\% null assignments relative to all real routes, divided by the FLOP ideal. The median share reaches 68--77\% at $TK/E\ge512$ rows per expert (Figure~\ref{fig:sweep-training}b).

Equation~\eqref{eq:train-time} explains why the share dips at smaller loads. The inferred cost per active expert stays near 0.90\,\textmu s per MB of weights up to about 128 rows and rises from about 180 rows on (Figure~\ref{fig:sweep-training}a). Between 2 and 64 rows per expert, halving the routes in our balanced sweep leaves every expert with one tile, saving little time. Below one row per expert, null assignments leave some experts empty, eliminating their forward and input-gradient work. The balanced assignment makes this dip sharper than under learned routing (Appendix~\ref{app:shape-sweep}).

We derive a kernel-level execution cost model that accounts for expert weight traffic, tile rounding, route-dependent memory traffic and kernel launches (Appendix~\ref{app:cost-model}). Without fitted parameters, the model predicts the realized share of the FLOP-ideal saving across 330 measurements with a Pearson correlation of $0.985$ and an RMSE of 5.1 percentage points (Figure~\ref{fig:sweep-training}b; Appendix~\ref{app:shape-sweep}).

\subsection{Inference}
\label{exp:inference}

\paragraph{Overall and null-realized latency improvements.}
For 16 or more tokens, 50\% null assignments reduce latency in our optimized layer by 34--40\% in FP8 and 39--44\% in BF16 versus all-real routing, against a FLOP ideal of 43.6\%. Our optimized FP8 serving layer lowers latency at 16K tokens with 50\% null assignments from 3.32 to 1.52\,ms (Figure~\ref{exp:ablation}b), 54.1\% below the zero-expert reference. In~BF16, router padding, the gated combine and parallel alignment lower latency by 21.1\%, from 1.75 to 1.38\,ms, on top of a vLLM layer baseline that already avoids execution of null rows (Table~\ref{tab:ablation-payoff}).

\begin{figure}[t]
\centering
\includegraphics[width=\textwidth,
  alt={At one token, many shapes realize little of the ideal saving, especially in FP8. At 4K and 16K tokens, most highlighted model shapes cluster near the ideal in both precisions.}]{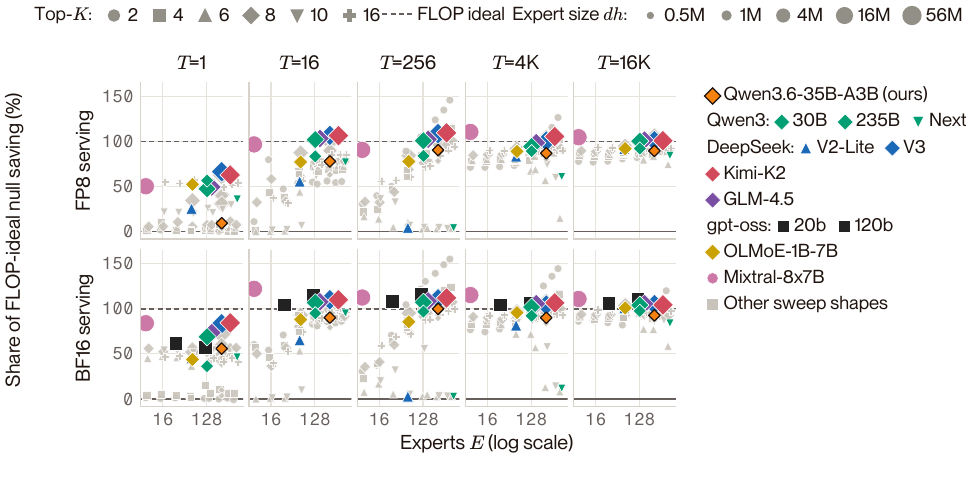}
\caption{Share of the FLOP-ideal null saving realized by our serving layers in FP8 (top) and BF16 (bottom) across the shape sweep, at five token counts $T$. Each mark represents a layer shape with $K\ge2$. We position it by the number of experts $E$ and offset it slightly by $K$. The symbol indicates $K$, and its size represents the expert size $dh$. The saving is that of 50\% null assignments over all real routes on the same layer measured against the FLOP ideal (compact $E+1$ router + routed and shared experts) that these assignments remove. Colored marks are the shapes of the indicated public models (Table~\ref{tab:sweep-published}).}
\label{exp:shape-sweep}
\end{figure}

\paragraph{Gains across layer shapes.}
For $K\ge2$, we time our optimized serving layers on 73 layer shapes in BF16 and 71 in FP8 (Figure~\ref{exp:shape-sweep}; Appendix~\ref{app:shape-sweep}). The BF16 sweep includes the reference model and eleven other public models. The FP8 sweep excludes the two gpt-oss shapes (Table~\ref{tab:sweep-published}). From 4K tokens on, they realize a median of 87--90\% of the FLOP-ideal null saving in FP8 and 91--95\% in BF16; the share varies more at fewer tokens.

\subsection{End-to-End Effect}
\label{exp:end-to-end}

With our implementation, null routing lowers training step time by 8.43\% relative to suppressed null choices (Appendix~\ref{app:replay}). The gain is relatively modest because routed experts occupy a small share of each step: null routing removes 42.7\% of routed-expert kernel time, but these kernels are active for only 13.91\% of the GPU span (Appendix~\ref{app:expert-profile}). At 50\% null assignments, request latency falls by 8.2--9.9\% for pretrained models from 35B to 397B parameters in distributed serving.

\FloatBarrier
\section{Conclusion}
We adapt pretrained MoEs to input-dependent computation and turn the resulting sparsity into wall-time savings. Of our three null-cycling initializations, two require no data and one uses training data to target a specified sparsity. Our training algorithms handle a variable number of real routes during routing, backpropagation and expert-parallel planning. Our inference kernels exclude null assignments from expert computation, alignment and communication. We plan to extend null-aware execution to other parallelism strategies and to microscaling formats supported by the latest hardware. By lowering the barrier to adaptive computation, we aim to close the gap between FLOP and wall-clock savings in increasingly dynamic models.

\textbf{AI disclosure.} We used generative AI tools to assist with manuscript and figure preparation and technical review.

\clearpage
\appendix
\counterwithin*{table}{section}
\renewcommand{\thetable}{\thesection\arabic{table}}
\def\theHtable{\thesection.\arabic{table}}
\counterwithin*{figure}{section}
\renewcommand{\thefigure}{\thesection\arabic{figure}}
\def\theHfigure{\thesection.\arabic{figure}}
\counterwithin*{algorithm}{section}
\renewcommand{\thealgorithm}{\thesection\arabic{algorithm}}
\def\theHalgorithm{\thesection.\arabic{algorithm}}

\etocdepthtag.toc{appendix}
\etocsettagdepth{mainmatter}{none}
\etocsettagdepth{appendix}{subsection}
\etocsettocstyle{\noindent{\Large\bfseries Appendix}\par\medskip\noindent\textbf{Contents}\par\smallskip}{\par}
\tableofcontents
\clearpage

\section{Notation}
\label{app:notation}

Table~\ref{tab:notation} lists the symbols and terms used throughout the paper.

\begingroup
\small
\renewcommand{\arraystretch}{1.12}
\setlength{\LTcapwidth}{\textwidth}
\begin{xltabular}{\textwidth}{@{}l X l@{}}
\caption{Notation. Index $i$ ranges over all $N$ choices, $e$ over real experts, $j$ over null choices, $t$ over tokens, $s$ over devices and $\ell$ over layers. The subscript $\varnothing$ marks quantities of the null row, which all $M$ null choices share.}
\label{tab:notation}\\
\toprule
Symbol(s) & Meaning & Defined \\
\midrule
\endfirsthead
\multicolumn{3}{@{}l}{\textit{Table~\thetable, continued}} \\
\toprule
Symbol(s) & Meaning & Defined \\
\midrule
\endhead
\bottomrule
\endlastfoot
\multicolumn{3}{@{}l}{\textit{Routing}} \\
$T$, $x_t$, $y_t$ & number of tokens; input and output of token $t$ & Sec.~\ref{sec:dynamic-computation} \\
$T_{\mathrm{glob}}$ & number of tokens summed over data-parallel ranks & Alg.~\ref{alg:null-layer} \\
$R_{\mathrm{EP}}$ & real routes summed over an expert-parallel group, $\sum_sL_s$ & Sec.~\ref{sec:ep-training} \\
$Y$, $\mathrm dY$ & stacked token outputs; their gradient & Alg.~\ref{alg:grouped} \\
$X$, $X_e$ & stacked token inputs; inputs gathered for expert $e$ & Alg.~\ref{alg:grouped} \\
$\mathrm d\widetilde X$ & per-route input gradients & Alg.~\ref{alg:grouped} \\
$d$, $h$, $\gamma$ & model width; expert width; $\gamma=2$ for gated experts & Sec.~\ref{sec:dynamic-computation}; App.~\ref{app:cost-model} \\
$g$, $f_e$, $\varphi$ & shared expert; routed expert $e$; expert activation & Eq.~\eqref{eq:conditional}; App.~\ref{app:cost-model} \\
$E$, $M$, $N$ & real experts; null choices; $N=E+M$ & Sec.~\ref{sec:dynamic-computation} \\
$K$, $K_t$ & selections per token; real routes of token $t$ & Sec.~\ref{sec:dynamic-computation} \\
$\mathcal S_t$ & choices selected by token $t$ & Sec.~\ref{sec:dynamic-computation} \\
$[N]$, $[E]$ & index sets $\{1,\dots,N\}$ and $\{1,\dots,E\}$ & Sec.~\ref{sec:dynamic-computation} \\
$\ell$, $\operatorname{mean}_\ell$ & layer index; average over MoE layers & Eqs.~\eqref{eq:objective}, \eqref{eq:null-gradient} \\
$w_e$, $u$ & router row of real expert $e$; null row & Sec.~\ref{sec:dynamic-computation} \\
$W_{\mathrm r}$ & router matrix: the real router rows $w_e$ stacked & Alg.~\ref{alg:null-layer} \\
$z_{t,e}$, $z_{t,\varnothing}$ & real logit; null logit, shared by all null choices & Sec.~\ref{sec:dynamic-computation} \\
$Z_t$ & normalizer of the router softmax over all $N$ choices & Alg.~\ref{alg:null-layer} \\
$z_{t,(k)}$ & $k$-th largest real logit of token $t$ & Eq.~\eqref{eq:calibrated-init} \\
$\mathcal C_t$ & candidate set: the $K$ real experts with token $t$'s largest logits, sorted by logit & Alg.~\ref{alg:null-layer} \\
$p_{t,i}$, $\bar p_i$ & router probability; its mean over tokens & Eq.~\eqref{eq:balance} \\
$a_{t,e}$ & mixture weight, normalized over selected real experts & Eq.~\eqref{eq:real-weights} \\
$R$, $q$ & real routes; null fraction $1-R/(TK)$ & Sec.~\ref{sec:dynamic-computation} \\
real route & a selected real expert of a token & Sec.~\ref{sec:dynamic-computation} \\
null choice, assignment & one of the $M$ zero-output choices; a selected null choice & Sec.~\ref{sec:dynamic-computation} \\
null row & router row $u$ shared by all null choices & Sec.~\ref{sec:dynamic-computation} \\
\midrule
\multicolumn{3}{@{}l}{\textit{Training and initialization}} \\
$c_i$, $c_\varnothing$ & selection frequency of choice $i$; summed over null choices & Eqs.~\eqref{eq:balance}, \eqref{eq:compact-balance} \\
$n_\varnothing$ & null assignments in the batch, $Tc_\varnothing$ & Eq.~\eqref{eq:compact-balance} \\
$\mathcal L$, $\mathcal L_{\mathrm{NTP}}$ & training objective; next-token loss & Eq.~\eqref{eq:objective} \\
$\mathcal L_{\mathrm{bal}}$, $\mathcal L_z$ & balancing loss; router z-loss (per layer $\ell$: $\mathcal L_{\mathrm{bal},\ell}$, $\mathcal L_{z,\ell}$) & Eq.~\eqref{eq:objective} \\
$\lambda_{\mathrm{bal}}$, $\lambda_z$ & loss coefficients & Eq.~\eqref{eq:objective} \\
$\tau$, $\operatorname{quant}_\tau$ & quantile level; coordinate-wise quantile & Sec.~\ref{sec:conversion} \\
$q_\star$, $K_\star$ & target null fraction; target real routes per token & Sec.~\ref{sec:conversion} \\
$\theta_t$ & calibration boundary of token $t$ & Eq.~\eqref{eq:calibrated-init} \\
$\delta_t$ & half the gap between the target's adjacent real logits; calibration margin & Eq.~\eqref{eq:calibration-margin} \\
$u^\star$, $v$ & calibrated null row; candidate row in the fit & Eq.~\eqref{eq:calibrated-init} \\
data-free null-cycling & mean and quantile initialization of $u$ & Sec.~\ref{sec:conversion} \\
\midrule
\multicolumn{3}{@{}l}{\textit{Execution}} \\
$n_e$, $o_e$ & real routes to expert $e$; their offset & Alg.~\ref{alg:grouped} \\
$\mathcal G_e$, $r(t,e)$ & tokens routed to $e$; row of route $(t,e)$ & Alg.~\ref{alg:grouped} \\
$\omega_t$ & offset of token $t$'s real routes in token order & Alg.~\ref{alg:null-layer} \\
$\alpha_e$, $\mathrm dA'_e$ & diagonal of mixture weights; activation gradient before weighting & Alg.~\ref{alg:grouped} \\
$\mathrm d\mathbf z$ & logit gradients stacked over tokens & Alg.~\ref{alg:null-layer} \\
$W^{\uparrow}_e$, $W^{\downarrow}_e$ & first and second projection of expert $e$ & App.~\ref{app:cost-model} \\
$H_e$, $A_e$, $O_e$, $O$ & preactivation, activation and output rows of expert $e$; all output rows, stacked & Alg.~\ref{alg:grouped} \\
$\mathrm d(\cdot)$, $J$ & loss gradient; Jacobian & Alg.~\ref{alg:grouped} \\
$b$, $\widetilde R$, $E_+$ & tile height (rows per scheduled block); scheduled rows; nonempty experts & Eq.~\eqref{eq:tiles} \\
$\beta$, $\mathrm{BW}$ & bytes per element; memory bandwidth & Eq.~\eqref{eq:weight-traffic} \\
$I_e$, $I^\star$ & arithmetic intensity of expert $e$; ridge point & Eq.~\eqref{eq:weight-traffic} \\
$\Delta_{\mathrm{exp}}$ & expert execution time & Eq.~\eqref{eq:weight-traffic} \\
$\Delta_{\mathrm{train}}$, $\Delta_0$, $\Delta_W$ & training-layer time; its route-independent part; time to read one expert's weights & Eq.~\eqref{eq:train-time} \\
$n^\star$ & rows per expert above which an expert GEMM is compute-bound, $\beta I^\star/2$ & Eq.~\eqref{eq:train-time} \\
$R_{\max}$ & static capacity of route buffers & Sec.~\ref{sec:efficient-execution} \\
$\nu$, $Q_{\mathrm{route}}$ & memory passes per real route; routed activation traffic & Eq.~\eqref{eq:route-traffic} \\
$P$, $L_s$, $T_s$ & devices; real routes and local tokens on device $s$ & Sec.~\ref{sec:efficient-execution} \\
$\rho$ & expert-parallel load imbalance & Sec.~\ref{sec:efficient-execution} \\
$\mathcal D_t$, $V$ & destination devices of token $t$; transport bytes & Eq.~\eqref{eq:transport} \\
$\sigma$, $\mathrm{scale}$ & raw FP8 group scale (not the sigmoid); its power-of-two rounding & Eq.~\eqref{eq:fp8-scale} \\
\end{xltabular}
\endgroup

\clearpage
\section{Extended Background}
\label{app:background}

\subsection{Methods with a Variable Number of Experts}
\label{app:prior-null}

A shared null logit acts as a per-token threshold \citep{kilian2026composing}: with $M\ge K$, the router selects every real expert whose logit $z_{t,e}$ is at least $z_{t,\varnothing}$, up to $K$ of them. Null routing therefore belongs to a broader family of routing methods that vary the number of real experts per token. Most of the methods reviewed here use a threshold \citep{li2023adaptivegating,huang2024harder,guo2025dynmoe,sun2026expertthreshold}. They differ in what sets the threshold, whether they cap the number of real experts per token, and how they hold its average to a budget.

The methods of Section~\ref{sec:dynamic-computation} differ in when null experts enter training and how their share is set. \citet{kilian2026composing} add them when upcycling a dense model into an MoE. After a dense warmup, they upcycle Qwen3 dense models of 0.6B and 1.7B parameters into vision-language MoEs with 64 experts and 5.3B and 18.7B total parameters. AdaMoE gives each null choice its own router row, copied from the original gate's real-expert rows so that the expanded router starts balanced across real and null choices, and it averages the null counts in the balancing loss \citep{zeng2024adamoe}. It fine-tunes Mixtral-8x7B with QLoRA on 1,000 examples per task and Llama2-7B with LoRA experts, and lowers the balancing weight between its two epochs. As in Eq.~\eqref{eq:real-weights}, AdaMoE normalizes mixture weights over the selected real experts only. On Mixtral-8x7B, the average number of real experts per token falls from 2 to 1.66, and FLOPs fall by 15.21\% on average. MoE++ trains zero, copy and constant experts from scratch \citep{jin2024moepp}. A zero expert outputs zero, a copy expert returns its input, and a constant expert replaces the input with a trainable vector. It weights the balancing terms of these zero-computation experts by a hyperparameter that sets their share of selections, and replicates them on every device, so assignments to them need no expert-parallel communication. Gating residuals pass each layer's router scores to the router of the next layer. Kilian et al.\ and AdaMoE report savings in expected FLOPs rather than wall-clock time, whereas MoE++ reports 1.1--2.1 times the expert forward throughput of a vanilla MoE of the same size, for models of 0.6B to 7B parameters.

LongCat-Flash brings zero-computation experts to a 560B-parameter foundation model pretrained on more than 20 trillion tokens \citep{longcat2025flash}. Each layer selects 12 experts per token from 512 FFN experts and 256 zero-computation experts. The latter return the input weighted by the router probability, so they act as copy experts rather than our zero-output null choices. LongCat-Flash targets eight FFN selections per token on average by adjusting the selection biases of the FFN experts after each step \citep{wang2024auxfree}. The zero-computation experts receive no bias and form a single group for device-level balancing. The model activates 18.6B--31.3B parameters per token, about 27B on average. The LongCat team reports 70.32\% accuracy on MMLU-Pro for its base model and up to 100.5 generated tokens per second per user on H800s \citep[Tables~2 and~6]{longcat2025flash}. These are whole-model results, not an ablation of zero-computation experts.

TC-MoE turns each expert $f_e$ into three choices, $f_e$, $-f_e$ and a zero expert that outputs zero, so that every expert has its own zero choice \citep{yan2025tcmoe}. It pretrains models with $K=2$ or $K=4$ on RedPajama and FineWeb, with a balancing loss adapted to the expanded choices and a reward loss over accuracy and the number of activated experts, and reduces the number of activated experts by up to 9\%.

Other methods vary the number of real experts per token without null choices. Expert-choice routing lets each expert select a fixed number of tokens, so that tokens receive varying numbers of experts; since an expert's selection depends on later tokens of the sequence, it is not causal \citep{zhou2022expertchoice,kilian2026composing}. Adaptive gating trains top-2 MoEs in which a token uses only its first expert unless the scores of its two experts lie within a threshold of each other, and reduces training time by up to 22.5\% \citep{li2023adaptivegating}. Top-$p$ routing selects experts in order of router probability until their cumulative probability exceeds a threshold $p$, and adds an entropy loss so that tokens concentrate probability on few experts; it outperforms top-2 routing by 0.7\% on average with fewer than 90\% of the activated parameters \citep{huang2024harder}. In XMoE, which combines small experts with a similar threshold router, configurations with smaller experts have higher latency than those with larger experts at equal FLOPs \citep{yang2024xmoe}. HMoE uses experts of different sizes and penalizes activated parameters in its loss, so that tokens shift toward small experts and the activated parameters vary even at a fixed number of experts \citep{wang2024hmoe}. DTop-p sets the top-$p$ threshold with a proportional--integral controller so that the average number of activated experts meets a target, and rescales the router logits of each layer so that layers can use different numbers of experts \citep{jin2026dtopp}. DynMoE activates every expert whose sigmoid score exceeds a trainable threshold of that expert, and adds or removes experts during training \citep{guo2025dynmoe}. ReMoE replaces top-$K$ selection and softmax with a ReLU router, whose nonzero outputs select the experts, and holds the average number of active experts at a target with a sparsity penalty whose coefficient it adapts during training \citep{wang2025remoe}. Expert threshold routing sends a token to every expert whose score exceeds that expert's threshold, an exponential moving average estimated from the scores of all tokens. It balances load without auxiliary losses and keeps routing causal \citep{sun2026expertthreshold}. Mixture-of-Depths instead routes a fixed number of tokens per layer through each block and lets the rest skip it \citep{raposo2024mod}.

\subsection{Router Initializations}
\label{app:init-groups}

Table~\ref{tab:init-groups} groups the router initializations reviewed in Section~\ref{sec:router-initialization} by target.

\begin{table}[htbp]
\centering
\caption{Existing router initializations, grouped by target (Section~\ref{sec:router-initialization}).}
\label{tab:init-groups}
\small
\begin{tabular}{@{}l>{\raggedright\arraybackslash}p{0.40\textwidth}>{\raggedright\arraybackslash}p{0.34\textwidth}@{}}
\toprule
Group & Target & Methods \\
\midrule
Symmetric & None (zero-mean or zero), training from scratch & \citet{shazeer2017outrageously} \\
 & None (zero-mean or zero), dense-to-MoE upcycling & \citet{komatsuzaki2023sparse,nakamura2025drop} \\
\midrule
Function-preserving & Source function, exactly (identical upcycled experts) & \citet{he2024upcycling} \\
 & Source function, approximately (copied experts or router rows) & \citet{dwivedi2026expert,zeng2024adamoe} \\
\midrule
Target-fitted & Pretrained weights or representations & \citet{zhang2022moefication,ran2025router} \\
 & Calibration data: expert suitability & \citet{hui2024upit} \\
 & Calibration data: output norm & \citet{szatkowski2024d2dmoe} \\
 & Calibration data: cluster membership & \citet{chu2026cluster} \\
\bottomrule
\end{tabular}
\end{table}

\subsection{Execution Cost Model}
\label{app:cost-model}

Each expert $e$ applies an up-projection $W^{\uparrow}_e\in\mathbb R^{d\times\gamma h}$, a row-local activation $\varphi$ and a down-projection $W^{\downarrow}_e\in\mathbb R^{h\times d}$, with expert width $h$ and $\gamma=2$ for gated experts. With $\beta$ bytes per element and memory bandwidth $\mathrm{BW}$, the arithmetic intensity $I_e$ of expert $e$ and the expert time $\Delta_{\mathrm{exp}}$ satisfy
\begin{equation}
I_e=\left[\frac{\beta}{2n_e}+\frac{\beta}{\gamma+1}\left(\frac1d+\frac1h\right)\right]^{-1}<\frac{2n_e}{\beta},\qquad
\Delta_{\mathrm{exp}}\ge\frac{\beta(\gamma+1)\,d\,h\,E_+}{\mathrm{BW}}.
\label{eq:weight-traffic}
\end{equation}
Weight reads therefore scale with the number of nonempty experts $E_+$, not $R$, and experts with $n_e<\beta I^\star/2$ are memory-bound, below the ridge point $I^\star$ \citep{williams2009roofline,guo2025sonicmoe}. Within a device, routed activations cost
\begin{equation}
Q_{\mathrm{route}}=\nu\,\beta\,R\,d,
\label{eq:route-traffic}
\end{equation}
bytes of memory traffic, where $\nu$ counts memory passes per real route.

In the case of training, we derive Eq.~\eqref{eq:train-time} in Section~\ref{sec:efficient-execution} by setting $n^\star=\beta I^\star/2$, where $I^\star$ is peak throughput divided by memory bandwidth. Assume $b\le n^\star$ and one full weight read per block. Each forward and input-gradient block is then memory-bound and costs $\Delta_W=\beta(\gamma+1)dh/\mathrm{BW}$ in weight reads. Each pass uses $\widetilde R/b$ blocks.

The weight-gradient GEMMs write every expert's gradient, which takes at least $E\Delta_W$, while their arithmetic takes $R\Delta_W/n^\star$ at peak throughput. Taking the larger of these times gives the second term in brackets. We count route-dependent traffic, including intermediate activations of width $h$, in $Q_{\mathrm{route}}$, so $\nu$ counts effective passes. The term $\Delta_0(T)$ collects work that is independent of the routing decisions, including the router projection, shared expert, losses and fixed kernel launches. Appendix~\ref{app:shape-sweep} compares the full kernel-level model with layer timings from the shape sweep and uses profiled layer measurements to examine the cost of individual GEMMs.

The reduced model ignores two cache effects. First, L1 and L2 caches can serve repeated reads of the same weights or rows. Second, contention for the same cache lines can slow a read beyond what its byte count suggests. For example, the gathered expert GEMM in Appendix~\ref{app:training-fusions} slowed down when many thread blocks read the same source row. Apart from the launches in $\Delta_0(T)$, the reduced model also omits launch overhead and communication (Table~\ref{tab:scaling}).

\begin{table}[htbp]
\centering
\caption{What each execution cost scales with.}
\label{tab:scaling}
\begin{tabular}{llc}
\toprule
Cost & Scales with & Eq. \\
\midrule
GEMM FLOPs & $R$ & --- \\
Scheduled tiles & $\widetilde R$ & \eqref{eq:tiles} \\
Expert-weight reads & $E_+$ & \eqref{eq:weight-traffic} \\
Weight-gradient writes (training) & $E$ & \eqref{eq:train-time} \\
Buffer memory & $R_{\max}$ & --- \\
Launch overhead & kernels per step & --- \\
Routed activation traffic & $\nu R$ & \eqref{eq:route-traffic} \\
Step time under EP & $\max_sL_s$ & --- \\
Transport bytes & $\sum_t\lvert\mathcal D_t\rvert$ & \eqref{eq:transport} \\
\bottomrule
\end{tabular}
\end{table}

\clearpage
\section{Null-Row Learning and Calibration}

\subsection{Null-Row Learning}
\label{app:null-learning}

Training minimizes the NTP loss with load-balancing \citep{fedus2022switch} and router z-loss \citep{zoph2022stmoe}:
\par\vspace{1em}
\noindent\begin{minipage}{\linewidth}
\begin{equation}
\mathcal L=\eqnmarkbox[eqContext]{mp-ntp-loss}{\mathcal L_{\mathrm{NTP}}}
+\eqnmarkbox[eqInk]{mp-balancing-loss}{\lambda_{\mathrm{bal}}\operatorname{mean}_{\ell}\mathcal L_{\mathrm{bal},\ell}}
+\eqnmarkbox[eqContext]{mp-stability-loss}{\lambda_z\operatorname{mean}_{\ell}\mathcal L_{z,\ell}}.
\label{eq:objective}
\end{equation}
\annotate[yshift=0.5em]{above,left}{mp-ntp-loss}{NTP loss}
\annotate[yshift=-0.5em]{below,left,label below}{mp-balancing-loss}{balance routing choices}
\annotate[yshift=0.5em]{above,left}{mp-stability-loss}{stabilize router logits}
\end{minipage}
\par\vspace{1em}
Here $\operatorname{mean}_{\ell}$ averages over MoE layers, and $\lambda_{\mathrm{bal}}$ and $\lambda_z$ weight the balancing and z-loss terms. Appendix~\ref{app:null-layer} defines the balancing statistics. Mixture weights are normalized over the selected real experts only:

\par\vspace{0.6em}
\noindent\begin{minipage}{\linewidth}
\begin{equation}
a_{t,e}=\frac{\exp(z_{t,e})}{\eqnmarkbox[eqInk]{mp-real-normalizer}{\sum_{e'\in\mathcal S_t\cap[E]}\exp(z_{t,e'})}},\qquad e\in\mathcal S_t\cap[E].
\label{eq:real-weights}
\end{equation}
\annotate[yshift=-0.5em]{below,left,label below}{mp-real-normalizer}{normalize selected real experts only}
\end{minipage}
\par\vspace{1em}
With $x_t$ and the real logits fixed, selection is locally constant away from routing boundaries, and Eq.~\eqref{eq:real-weights} excludes the null logit from mixture weights. The derivative stated below, $\partial\mathcal L_{\mathrm{NTP}}/\partial u$, is therefore zero almost everywhere. Crossing a boundary can change the output, and the classical derivative need not exist at ties. Under ordinary backpropagation,
\begin{equation}
\begin{aligned}
\frac{\partial\mathcal L_{\mathrm{NTP}}}{\partial u}&=0\quad\text{a.e.},\\
\frac{\partial\mathcal L}{\partial u}&=\lambda_{\mathrm{bal}}\frac{\partial\,\operatorname{mean}_\ell\mathcal L_{\mathrm{bal},\ell}}{\partial u}+\lambda_z\frac{\partial\,\operatorname{mean}_\ell\mathcal L_{z,\ell}}{\partial u}.
\end{aligned}
\label{eq:null-gradient}
\end{equation}
A zero direct NTP gradient does not necessarily imply fixed routing: auxiliary losses and weight decay update $u$ directly. The NTP loss can also change the representations $x_t$ and real router rows $w_e$, shifting $u^\top x_t$ relative to the real logits. These indirect changes can move tokens across routing boundaries, but may not undo the effects of a poorly initialized $u$.

\subsection{Calibration Protocol}
\label{app:calibration}

\paragraph{Budget selection.} Following \citet{kilian2026composing}, we choose $M$ so that $M/(E+M)\approx q_\star$ for a target null fraction $q_\star$. For calibration, we set $K_\star=\operatorname{round}\bigl(K(1-q_\star)\bigr)$ and clip it to $[\max(0,K-M),K]$, the feasible real-route range. These choices couple the calibration and balancing targets.

We run four forward passes through the unconverted model, one per 32K sequence from the training distribution. At each layer, we retain the first 2,048 non-padding router inputs per sequence, for a total of 8,192 inputs per layer. We solve the least-squares problem of Eq.~\eqref{eq:calibrated-init} in FP64 through a singular value decomposition, without regularization.

\paragraph{Solver assumptions.} Let $X\in\mathbb R^{n\times d}$ stack the $n$ recorded inputs $x_t^\top$ of one layer and $\theta\in\mathbb R^n$ their targets, so that Eq.~\eqref{eq:calibrated-init} minimizes $\lVert Xv-\theta\rVert_2^2$. The minimizer is unique if and only if $X$ has full column rank $d$, that is, if the inputs span all $d$ input directions. This requires $n\ge d$, but $n\ge d$ is not sufficient: if the inputs lie in a lower-dimensional subspace, the component of $v$ orthogonal to it changes no fitted logit and is therefore not determined by the data, yet it would set part of the null logit of later inputs outside that subspace. With 8,192 inputs per layer and $d=2{,}048$ in our model, $n=4d$. All 40 recorded input matrices have full column rank, with condition numbers between 101 and 5,235. A rank test in FP32 with the default tolerance reported ranks as low as 1,269 for the same matrices, so we determine the rank and solve in FP64. The conditioning of $X$ sets how strongly errors in $\theta$ move $u^\star$; FP64 arithmetic and the singular value decomposition keep rounding error small, but neither removes the fit residual.

\paragraph{Open-loop fitting.} For each calibration sequence, we record all router inputs in one forward pass through the unconverted model. We therefore fit each layer on inputs produced with all $K$ routes real in every preceding layer. After conversion, a layer that selects null routes produces a different output, changing the inputs to every subsequent layer. Later null rows then operate on inputs that differ from those used for fitting. Even when the row fits the recorded inputs accurately, its layer's number of real routes can therefore differ from $K_\star$.

\paragraph{Route-count margin and ties.} Assume $1\le K_\star<E$, $K_\star\le K$, and enough null choices to fill the unused slots ($M\ge K-K_\star$). For a positive adjacent-logit gap, the half-gap $\delta_t$ gives a sufficient condition for retaining $K_\star$ real routes:
\begin{equation}
\delta_t=\tfrac12\bigl(z_{t,(K_\star)}-z_{t,(K_\star+1)}\bigr)>0,\qquad
\bigl|u^{\star\top}x_t-\theta_t\bigr|<\delta_t.
\label{eq:calibration-margin}
\end{equation}
The unweighted least-squares objective does not scale errors by $\delta_t$, so a small aggregate fitting error can still miss narrow-gap tokens (Figure~\ref{fig:null-row-init}b).

With enough null choices to fill the remaining slots, real-wins-ties selection gives $K_t=\min\bigl(K,\bigl|\{e\in[E]:z_{t,e}\ge z_{t,\varnothing}\}\bigr|\bigr)$. A tied target pair has $\delta_t=0$, so Eq.~\eqref{eq:calibration-margin} gives no positive tolerance. If the fitted null logit equals this tied value, the rule selects every real expert at or above it, up to $K$, not necessarily exactly $K_\star+1$ experts. In particular, $K_\star=K$ cannot yield $K+1$ routes, and any null logit at or below $z_{t,(K)}$ retains $K$.

\clearpage
\section{Execution Details}
\label{app:optimizations}

For each optimization in Sections~\ref{sec:training-execution} and~\ref{sec:inference-fusion}, Table~\ref{tab:optimizations} lists the existing methods it builds on, the operations it eliminates and the settings in which it applies. We describe the full null-aware layer, the generic optimizations and the expert-parallel implementation below.

\begin{table}[!htbp]
\centering
\small
\caption{Our execution changes. \emph{Null}: \checkmark\ if the change exists only because of null routing; otherwise it is a generic MoE optimization that removes work that null routing leaves behind. \emph{Removes} gives the work or cost that the change eliminates, in the terms of Section~\ref{sec:efficient-execution} or as stated; ``launches'' are per-step kernel launches. Without expert parallelism, every device holds all experts, which still permits data parallelism and FSDP, and serving uses vLLM; expert-parallel training uses MoonEP (Section~\ref{sec:ep-training}) and expert-parallel serving uses DeepEP or MegaMoE (Section~\ref{sec:ep-inference}). The following changes apply only without expert parallelism. In training, they are selection without null copies, compact balancing statistics, fused routing and statistics, the single-survivor shortcut, compact score-gradient fusion, router tiles sized by token count and gathered loads. In inference, they are all changes from null-excluding alignment to the gated shared and routed combine. The planning target, untransported null assignments and receive counts apply only with expert parallelism; the remaining changes apply in both settings.}
\label{tab:optimizations}
\renewcommand{\arraystretch}{1.12}
\begin{tabularx}{\textwidth}{@{}>{\raggedright\arraybackslash}p{0.27\textwidth} c >{\raggedright\arraybackslash}p{0.19\textwidth} >{\raggedright\arraybackslash}X@{}}
\toprule
Change & Null & Builds on & Removes \\
\midrule
\multicolumn{4}{@{}l}{\textit{Training (Section~\ref{sec:training-execution})}} \\
Selection without null copies & \checkmark & SonicMoE top-$K$ & work in $M$ \\
Compact balancing statistics ($E+1$) & \checkmark & Kilian et al.\ loss & work in $M$ \\
Real-route metadata under static $R_{\max}$ & \checkmark & Megatron offsets & work on $R_{\max}-R$ unused rows \\
Fused routing and statistics, no atomics & & SonicMoE router & launches; counter clearing \\
Single-survivor shortcut & \checkmark & --- & $\mathrm da$ reads and VJP when $K_t=1$ \\
Compact score-gradient fusion & & SonicMoE backward & dense $T\times K$ scatter and read \\
Router tiles sized by token count & & our fused router & idle blocks at small $T$; long loops at large $T$ \\
Gathered loads skip idle tile slots & & QuACK gathered GEMM & loads for empty row slots \\
Planning target $R_{\mathrm{EP}}/P$ & \checkmark & MoonEP & imbalance $\rho$ from a $TK$-sized target \\
Null assignments not transported & \checkmark & MoonEP; MoE++ & null traffic in $V$ \\
\midrule
\multicolumn{4}{@{}l}{\textit{Inference (Section~\ref{sec:inference-fusion})}} \\
Fused null router & \checkmark & Section~\ref{sec:fused-routing-training} selection & work in $M$ \\
Router padded to a multiple of 8 rows & \checkmark & cuBLAS router GEMM & slow kernel for $E+1$ rows \\
Null-excluding alignment, validity checks & \checkmark & vLLM alignment & padded null rows in $\widetilde R$ \\
Single-kernel tiny-decode alignment & \checkmark & vLLM alignment & launches \\
Parallel large-batch alignment & & vLLM alignment & single-block counting \\
BF16 first projection with SiLU & & SonicMoE epilogue & $\nu$; dense $T\times K$ SiLU pass \\
Decode second projection with combine & & vLLM fused MoE & $\nu$; dense $T\times K$ sum; launches \\
FP8 SiLU and power-of-two quantization & & vLLM, DeepGEMM & $\nu$; dense $T\times K$ pass; launches \\
Real-row FP8 producer and consumer & \checkmark & FP8 producer (row above) & null-row stores \\
FP8 activation per token & & FP8 producer & one program per route slot \\
Persistent FP8 GEMM grid & & vLLM fused MoE & programs for empty tiles of $R_{\max}$ \\
Gated shared and routed combine & & vLLM shared expert & separate gate and add passes \\
Receive counts bound expert kernels & & vLLM over DeepEP & sweeps over $R_{\max}$ \\
Null assignments not transported & \checkmark & DeepEP; MegaMoE; MoE++ & null traffic in $V$ \\
\bottomrule
\end{tabularx}
\end{table}

\subsection{Grouped and Null-Aware Layers}
\label{app:null-layer}

Algorithm~\ref{alg:grouped} gives the grouped execution of a generic expert layer (Section~\ref{sec:efficient-execution}), and Algorithm~\ref{alg:null-layer} gives the full null-aware layer of Section~\ref{sec:training-execution}. Step numbers match those cited in the main text.

\noindent\begin{minipage}{\linewidth}
\paragraph{Compact balancing statistics (steps 5--7).} The load-balancing loss over $N=E+M$ routing choices is \citep{fedus2022switch}
\par\vspace{1.5em}
\begin{equation}
\mathcal L_{\mathrm{bal}}=N\sum_{i=1}^{N}\eqnmarkbox[eqContext]{mp-selection-frequency}{c_i}\,\eqnmarkbox[eqInk]{mp-router-probability}{\bar p_i},\qquad c_i=\frac1T\sum_{t=1}^{T}\mathbf 1[i\in\mathcal S_t],
\label{eq:balance}
\end{equation}
\annotate[yshift=1em]{above,left}{mp-selection-frequency}{observed selections}
\annotate[yshift=1em]{above,right}{mp-router-probability}{mean router probability}
\end{minipage}
\par\vspace{0.8em}
where $c_i$ is the selection frequency and $\bar p_i$ the router's mean softmax probability for choice $i$. Both averages use the same pool of $T$ tokens, which can span the global batch \citep{qiu2025demons}. All null choices share one logit and hence one probability $p_{t,\varnothing}$ per token and mean probability $\bar p_\varnothing$. Eq.~\eqref{eq:balance} therefore reduces to
\begin{equation}
\mathcal L_{\mathrm{bal}}=N\left[\sum_{e=1}^{E}c_e\bar p_e+c_\varnothing\,\bar p_\varnothing\right],
\qquad c_\varnothing=\sum_{j=1}^{M}c_{E+j}=\frac{n_\varnothing}{T}.
\label{eq:compact-balance}
\end{equation}
This is the balancing loss of \citet{kilian2026composing}; it coincides with AdaMoE's averaged-null form \citep{zeng2024adamoe} when all null rows are equal. It remains exact when tie-breaking assigns different counts to individual null choices, because only their sum $c_\varnothing$ enters. Here $T$ is the pool that balancing averages over; under global-batch balancing, it is $T_{\mathrm{glob}}$. Data-parallel ranks sum these $E+1$ counts, and each rank differentiates only its local mean probabilities.

\begin{algorithm}[tbp]
\caption{Grouped execution of a generic expert layer.}
\label{alg:grouped}
\small
\raggedright
\textbf{Input.} $X\in\mathbb R^{T\times d}$; selections $\{\mathcal S_t\}$; weights $\{a_{t,e}\}$; expert weights $\{W^{\uparrow}_e,W^{\downarrow}_e\}$; $\varphi$; $g$. \textbf{Backward input.} $\mathrm dY=\partial\mathcal L/\partial Y$.

\medskip
\renewcommand{\arraystretch}{1.15}
\begin{tabularx}{\textwidth}{@{}r >{\raggedright\arraybackslash}p{0.56\textwidth} >{\raggedright\arraybackslash}X@{}}
\toprule
Step & Operation & Note \\
\midrule
\multicolumn{3}{@{}l}{\textit{Forward}} \\
1 & $n_e\leftarrow\lvert\{t:e\in\mathcal S_t\}\rvert$ for $e\in[E]$ & device histogram \\
2 & $o_1\leftarrow0$; $o_{e+1}\leftarrow o_e+n_e$ & device exclusive scan \\
3 & $\mathcal G_e\leftarrow$ tokens routed to $e$; $r(t,e)\leftarrow o_e+{}$position of $t$ in $\mathcal G_e$ & permutation \\
4 & \textbf{parallel for} $e$ with $n_e>0$: & one grouped launch \\
5 & $\quad X_e\leftarrow X[\mathcal G_e]$ & gather \\
6 & $\quad H_e\leftarrow X_eW^{\uparrow}_e$ & rows $n_e$; $n_e\times\gamma h$ \\
7 & $\quad A_e\leftarrow\varphi(H_e)$ & row-local \\
8 & $\quad O_e\leftarrow A_eW^{\downarrow}_e$ & rows $n_e$; $n_e\times d$ \\
9 & \textbf{parallel for} $t$: $y_t\leftarrow g(x_t)+\sum_{e\in\mathcal S_t\cap[E]}a_{t,e}\,O[r(t,e)]$ & weighted combine \\
10 & save $X$, $\{H_e\}$, $\{\mathcal G_e\}$, $o$, $a$ & \\
\midrule
\multicolumn{3}{@{}l}{\textit{Backward}} \\
11 & \textbf{parallel for} $e$ with $n_e>0$: & \\
12 & $\quad \mathrm dY_e\leftarrow \mathrm dY[\mathcal G_e]$; $\alpha_e\leftarrow\operatorname{diag}(a_{\mathcal G_e,e})$ & gather \\
13 & $\quad \mathrm dA'_e\leftarrow \mathrm dY_e\,W^{\downarrow\top}_e$ & rows $n_e$ \\
14 & $\quad A_e\leftarrow\varphi(H_e)$ & recompute \\
15 & $\quad \partial\mathcal L/\partial a_{t,e}\leftarrow\langle \mathrm dA'_e[r(t,e)-o_e],\,A_e[r(t,e)-o_e]\rangle$ & routing-weight gradient \\
16 & $\quad \mathrm dH_e\leftarrow J_\varphi(H_e)^{\top}\left(\alpha_e\,\mathrm dA'_e\right)$ & row-wise \\
17 & $\quad \mathrm dW^{\downarrow}_e\leftarrow(\alpha_eA_e)^{\top}\mathrm dY_e$ & reduction over $n_e$ \\
18 & $\quad \mathrm d\widetilde X_e\leftarrow \mathrm dH_e\,W^{\uparrow\top}_e$ & rows $n_e$ \\
19 & $\quad \mathrm dW^{\uparrow}_e\leftarrow X_e^{\top}\mathrm dH_e$ & reduction over $n_e$ \\
20 & \textbf{parallel for} $t$: $\mathrm dx_t\leftarrow J_g(x_t)^{\top}\mathrm dy_t+\sum_{e\in\mathcal S_t\cap[E]}\mathrm d\widetilde X[r(t,e)]$ & gradient combine \\
\bottomrule
\end{tabularx}

\medskip
\textit{$J$ denotes a Jacobian and $\mathrm d(\cdot)$ a loss gradient. Parameter gradients of $g$ are omitted. For the grouped forward and backward passes, see \citet[Algs.~1, 3, 5; App.~C]{guo2025sonicmoe}. For the role of $n_e$ in each matrix product, see \citet[Table~15]{tao2026olmocore}.}
\end{algorithm}

\begin{algorithm}[tbp]
\caption{Null-aware expert layer with real-route execution. Steps marked $\star$ are null-specific or our changes; unmarked steps follow SonicMoE and Algorithm~\ref{alg:grouped}.}
\label{alg:null-layer}
\small
\raggedright
\textbf{Input.} $X\in\mathbb R^{T\times d}$; real router rows $W_{\mathrm r}=[w_1,\dots,w_E]^\top$; null row $u$; number of null choices $M$; $K$; expert weights $\{W^{\uparrow}_e,W^{\downarrow}_e\}$; $\varphi$; shared expert $g$. \textbf{Backward input.} $\mathrm dY$; auxiliary losses of Eq.~\eqref{eq:objective}.

\medskip
\renewcommand{\arraystretch}{1.15}
\begin{tabularx}{\textwidth}{@{}r >{\raggedright\arraybackslash}p{0.56\textwidth} >{\raggedright\arraybackslash}X@{}}
\toprule
Step & Operation & Note \\
\midrule
\multicolumn{3}{@{}l}{\textit{Forward: routing}} \\
1$^\star$ & $[z_{t,1},\dots,z_{t,E},z_{t,\varnothing}]\leftarrow[W_{\mathrm r};u^\top]\,x_t$ & one GEMM, $E+1$ rows padded to a multiple of 8 \\
2 & $\mathcal C_t\leftarrow$ the $K$ real experts with the largest logits, sorted & SonicMoE top-$K$ \\
3$^\star$ & \textbf{for} $k=1,\dots,K$: slot $k\leftarrow$ next $e\in\mathcal C_t$ if $z_{t,e}\ge z_{t,\varnothing}$ or all $M$ null choices used, else a null choice; gives $\mathcal S_t$, $K_t$ & merge; no null copies \\
4$^\star$ & $a_{t,e}\leftarrow$ Eq.~\eqref{eq:real-weights} for $e\in\mathcal S_t\cap[E]$ & real-only softmax \\
5$^\star$ & $p_{t,e}$, $p_{t,\varnothing}$ from the softmax over all $E+M$ choices; its log-normalizer $\log Z_t$ & $E+1$ columns; auxiliary \\
6$^\star$ & partial counts of $\mathcal S_t$ per token tile & registers; no atomics; tile size set by $T$ \\
7$^\star$ & $n_e$, $n_\varnothing\leftarrow$ sums of partial counts; $o_1\leftarrow0$, $o_{e+1}\leftarrow o_e+n_e$; $R\leftarrow o_{E+1}$; $\omega_1\leftarrow0$, $\omega_{t+1}\leftarrow\omega_t+K_t$ & device-resident; $c_e=n_e/T_{\mathrm{glob}}$, $c_\varnothing=n_\varnothing/T_{\mathrm{glob}}$ after summing counts over data-parallel ranks \\
8$^\star$ & $\mathcal G_e$, $r(t,e)$ for real routes only & real rows only \\
\multicolumn{3}{@{}l}{\textit{Forward: experts and combine}} \\
9 & \textbf{parallel for} $e$ with $n_e>0$: & packed rows: $R\le R_{\max}$ \\
10$^\star$ & $\quad X_e\leftarrow X[\mathcal G_e]$; $H_e\leftarrow X_eW^{\uparrow}_e$ & fused gather; sparse tiles load only valid rows \\
11 & $\quad A_e\leftarrow\varphi(H_e)$; $O_e\leftarrow A_eW^{\downarrow}_e$ & fused epilogue \\
12$^\star$ & \textbf{parallel for} $t$: $y_t\leftarrow g(x_t)+\sum_{e\in\mathcal S_t\cap[E]}a_{t,e}\,O[r(t,e)]$ & $K_t$ terms via $\omega_t$ \\
13$^\star$ & save $X$, $\{H_e\}$, $\{\mathcal G_e\}$, $r$, $o$, $\omega$, $a$, $\mathcal S$, $p$, $\log Z$ & compact layout \\
\midrule
\multicolumn{3}{@{}l}{\textit{Backward}} \\
14 & $\mathrm dp_{t,\cdot}$, $\mathrm d\log Z_t\leftarrow$ derivatives of $\mathcal L_{\mathrm{bal}}$, $\mathcal L_z$ & auxiliary losses \\
15 & steps 11--19 of Algorithm~\ref{alg:grouped} & $\mathrm da$ in expert order, length $R$ \\
16$^\star$ & \textbf{parallel for} $t$: $\mathrm dz_{t,\cdot}\leftarrow0$; $K_t\leftarrow\omega_{t+1}-\omega_t$ & \\
17$^\star$ & $\quad$\textbf{if} $K_t\ge2$: read $\mathrm da_{t,e}$, $e\in\mathcal S_t\cap[E]$, at $r(t,e)$; $\mathrm dz_{t,e}\leftarrow a_{t,e}\bigl(\mathrm da_{t,e}-\sum_{e'\in\mathcal S_t\cap[E]}a_{t,e'}\,\mathrm da_{t,e'}\bigr)$ for $e\in\mathcal S_t\cap[E]$ & softmax VJP; no dense $T\times K$ scatter \\
18$^\star$ & $\quad$\textbf{else} ($K_t\le1$): no NTP loss term; $\mathrm da$ is not read & single-survivor shortcut \\
19$^\star$ & $\quad\mathrm dz_{t,e}\mathrel{+}=$ auxiliary terms from step 14 for all $e\in[E]$; $\mathrm dz_{t,\varnothing}\leftarrow$ auxiliary gradient of the shared null logit, summed over its $M$ copies & Eq.~\eqref{eq:null-gradient} \\
20 & $\mathrm d[W_{\mathrm r};u^\top]\leftarrow\mathrm d\mathbf z^{\top}X$; $\mathrm dx_t\leftarrow J_g(x_t)^{\top}\mathrm dy_t+\sum_{e\in\mathcal S_t\cap[E]}\mathrm d\widetilde X[r(t,e)]+[W_{\mathrm r};u^\top]^{\top}\mathrm dz_t$ & router and input gradients \\
\bottomrule
\end{tabularx}

\medskip
\textit{$\mathrm d\mathbf z$ stacks the logit gradients $\mathrm dz_t$ over tokens; parameter gradients of $g$ are omitted. The steps show training without expert parallelism; Section~\ref{sec:ep-training} describes the expert-parallel variant.}
\end{algorithm}

\subsection{Generic Training Optimizations}
\label{app:training-fusions}

\paragraph{Counts without atomics.} Each thread block counts the expert IDs of its token tile on chip and writes the result to its own column of a partial-count matrix; a prefix kernel reduces these columns into counts $n_e$ and offsets $o_e$ (steps 6--7). Because no thread blocks update a shared counter, no global atomic operations are needed and no counter must be cleared before each step, which also keeps the step safe for CUDA Graph replay \citep{nvidia2026cudagraphs}. The histogram itself is standard: GPU radix sort counts digits per block and scans these counts in the same way \citep{merrill2011radix}. The last expert offset $o_{E+1}=R$ marks the end of the real routes, so step~8 builds the gather and scatter maps for just those $R$ rows. The null count $n_\varnothing=TK-R$ supplies the null frequency $c_\varnothing$ in Eq.~\eqref{eq:compact-balance}, which enters the balancing-loss gradient in step~14.

\paragraph{Compact score-gradient fusion.} The router backward needs, for each token $t$ and each of its selected real experts $e$, the score gradient $\mathrm da_{t,e}=\partial\mathcal L/\partial a_{t,e}$, the gradient of the loss with respect to the mixture weight. The expert backward pass produces one gradient per real route in the same order as the forward pass, grouped by expert. The gradient of route $(t,e)$ is at row $r(t,e)$ (step 15). The router backward instead works per token, because the softmax vector--Jacobian product of Eq.~\eqref{eq:real-weights} combines all $K_t$ score gradients of one token: $\mathrm dz_{t,e}=a_{t,e}\bigl(\mathrm da_{t,e}-\sum_{e'\in\mathcal S_t\cap[E]}a_{t,e'}\,\mathrm da_{t,e'}\bigr)$. SonicMoE bridges these formats with a separate step that scatters the expert-ordered gradients into a dense $T\times K$ array in token order, which the router backward then reads \citep{guo2025sonicmoe}. Under null routing, a fraction $q$ of the slots of that array belong to null assignments; they only receive zeros, but are still written and read.

Our router backward instead reads the expert-ordered gradients directly. The real routes of token $t$ occupy the token-order positions $\omega_t,\dots,\omega_{t+1}-1$ of the saved selection, whose entries give their experts $e$, and the saved map $r(t,e)$ gives the row of each route's gradient (steps 16--17). One kernel then does what otherwise requires separate steps: it gathers the $K_t$ score gradients of each token, applies the single-survivor shortcut (step 18), computes the vector--Jacobian product, and adds the auxiliary derivatives (step 19). Only the auxiliary derivatives reach $z_{t,\varnothing}$ (Eq.~\eqref{eq:null-gradient}). This removes the dense scatter and the subsequent read: the dense path writes and reads $TK$ entries, of which $qTK$ are zeros, whereas the compact path reads only the $R$ real entries. Without null assignments, the fusion still removes the scatter step; with them, it also skips the $qTK$ zeros.

\paragraph{Router tiles sized by token count.} Our fused router and metadata kernels set the tokens per block from $T$, so that a call launches about 256 blocks; their minimum never exceeds one auxiliary pass. A fixed number of route lanes per thread block would give small batches few blocks and large batches long serial loops. Each block loops over the tokens in its tile and infers the null count from the real-expert histogram, avoiding a separate null column.

\paragraph{Gathered loads in sparse tiles.} Our training kernels use the same QuACK GEMM library as SonicMoE \citep{guo2025sonicmoe}. By default, QuACK gathers expert inputs with one load per row slot of a tile and points the slots past an expert's last row at source row 0. When experts receive few rows, as at small token counts or under null routing, most slots of their tiles are empty, and the thread blocks of all these tiles load the same source row. In our measurements, these duplicate loads made sparse-tile GEMMs slower and made their time depend on the memory address of row 0. A microbenchmark in which every streaming multiprocessor reads one row reproduced this dependence without the GEMM and pointed to contention among the L2 cache slices that serve the row. We point the empty slots at a row of the same expert, which spreads duplicate loads over many rows. Tiles that are at most a quarter full load only their valid rows; fuller tiles keep their duplicate loads, because a check per slot lowers load throughput there. The choice is made once per tile, and outputs are bitwise unchanged (step 10).

\subsection{Expert-Parallel Training Details}
\label{app:ep-training}

\paragraph{Why the slot-based target fails.} An unchanged planner compares each device's load with $KT_s$, a target sized for every route slot rather than for the routes that run. Under null routing, the loads sum to $R_{\mathrm{EP}}<TK$, so most devices fall below that target. The planner then replicates only where a load exceeds $KT_s$ and leaves $\rho$, measured against $R_{\mathrm{EP}}/P$, largely uncorrected (Figure~\ref{fig:null-training}c). With the real-route target $R_{\mathrm{EP}}/P$ of Section~\ref{sec:ep-training}, the per-device targets differ by at most one route when $R_{\mathrm{EP}}$ is not divisible by $P$.

\subsection{Inference Fusions}
\label{app:inference-fusions}

Each fusion below is selected by batch size and precision, with thresholds set by our kernel benchmarks. The fusions keep intermediates on device instead of writing and reading them to and from global memory \citep{nvidia2026bestpractices}.

\begin{figure}[tbp]
\centering
\includegraphics[width=\textwidth,
  alt={Seven real routes occupy 18 rows after sorting and padding when nine null slots count as expert 1. Marking nulls with minus one leaves ten rows, including three padding rows.}]{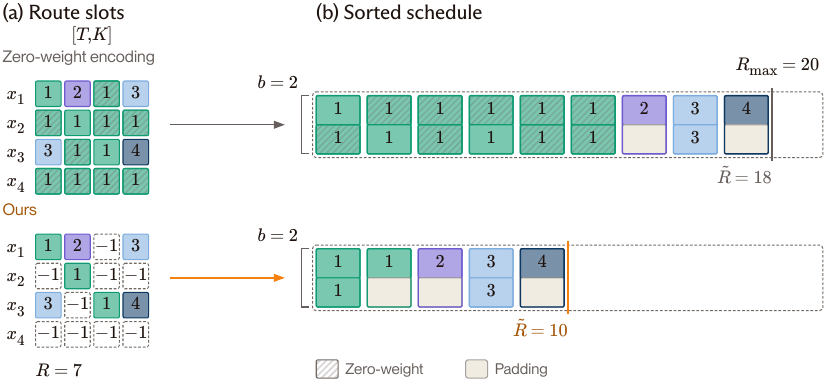}
\caption{Alignment of real routes for expert GEMMs, with tiles of $b=2$ rows. (a) The same routes under two encodings: null choices as a valid expert with zero weight (hatched), or as the invalid ID $-1$. (b) The zero-weight encoding aligns and computes the placeholder rows like real ones; masking null choices excludes them from the schedule, so $\widetilde R$ of Eq.~\eqref{eq:tiles} maps real work only.}
\label{fig:alignment}
\end{figure}

\paragraph{First projection with SiLU.} Following SonicMoE's epilogue fusion \citep{guo2025sonicmoe}, our BF16 kernel for the first projection computes the gate and up projections and applies SiLU gating before writing the result. Only the $h$-wide activation of each real route is written. The $\gamma h$-wide gate--up output, and the separate SiLU pass over all $T\times K$ route rows, are removed.

\paragraph{Decode second projection with combine.} In decode, we also fuse the second projection with the weighted combine. vLLM's fused MoE kernel already multiplies each output row by its weight $a_{t,e}$ \citep{kwon2023vllm}; each expert block of our kernel then atomically adds these rows to the source token's output accumulator in FP32. Per-route outputs are never stored, and the separate reduction kernel that typically runs over all $K$ slots of every token is avoided entirely.

\paragraph{FP8 SiLU and power-of-two quantization.} FP8 checkpoints store the input of the second projection quantized per group of 128 activations \citep{deepseek2024v3}. vLLM already fuses SiLU gating with this quantization, but its fused kernel produces linear FP32 scales. When DeepGEMM requires power-of-two scales stored as 8-bit exponents (UE8M0) \citep{zhao2025deepgemm}, as in our FP8 deployment, vLLM therefore falls back to two kernels: one writes the BF16 activation to memory, and one reads it back to quantize all $T\times K$ route rows, null slots included. Our route-aware producer computes SiLU gating, the BF16 rounding, the power-of-two scale and the FP8 conversion in one kernel, for real routes only, so the BF16 activation is never written.

The producer follows the unfused path's arithmetic. It rounds each gated activation to BF16 before taking the group maximum, because that rounding affects both the maximum and the quantized values. Keeping the native quantizer's clipping and nonfinite-value rules, the producer uses the following scale for each group:
\begin{equation}
\mathrm{scale}=2^{\lceil\log_2\sigma\rceil},\qquad \sigma=\max\!\left(\frac{\mathrm{amax}}{448},\,10^{-10}\right),
\label{eq:fp8-scale}
\end{equation}
where $\mathrm{amax}$ is the largest absolute value in the group and 448 is the largest magnitude representable in E4M3FN \citep{micikevicius2022fp8}.

\paragraph{Real-row FP8 producer and consumer.} We also apply the real-row constraint to this producer and its consumer. The producer checks route IDs before loading preactivations and writes quantized values and scales only for real routes. The down-projection consumer reads the validity maps of the same invocation, so both kernels agree on which rows contain data relevant to the computation. When an external interface requires every row to be readable regardless of validity, we implement a variant for dense readers that writes zero values with the scale that Eq.~\eqref{eq:fp8-scale} assigns to an all-zero group, $2^{-33}$, so those reads see exact zeros.

\paragraph{Tiny-decode alignment.} With $K=8$ and at most eight tokens, a batch has at most 64 route IDs. We sort all of them in one thread block, place null assignments last and write the real-expert blocks padded to 16 rows. This avoids separate counting, scan and scatter launches. The sort grows with $TK$ and uses only one block, so it cannot spread larger batches across the GPU. We restrict this kernel to the top-8, 16-row layout and use the general alignment path for other shapes.

\paragraph{Router padding.} At 129 or more tokens, cuBLAS runs the router GEMM with $E+1$ rows through a slower kernel that accumulates in BF16. We pad the router weight with zero rows to a multiple of 8, so that cuBLAS selects its regular kernel; our training router uses the same padded layout.

\paragraph{Large-batch kernels.} As $TK$ grows, a single block must count more routes, while kernels scheduled over the full capacity launch more programs for unused slots. At $TK\ge32{,}768$ we change three kernels to parallelize counting and reduce this excess work. Alignment runs vLLM's counting sort as three Triton kernels across the GPU instead of one thread block and keeps the same layout over the valid prefix. The FP8 activation producer launches one program per token that loops over its routes, instead of one program per route slot. Block-FP8 expert GEMMs with inner dimension at most 896 replace one program per tile of the capacity $R_{\max}$ by a persistent grid of two programs per streaming multiprocessor that loops over the tiles of real routes in vLLM's order; outputs are bit-identical.

\paragraph{Gated shared and routed combine.} vLLM multiplies the shared expert output by its sigmoid gate and adds the routed output in two passes over the $T\times d$ output. We fuse the two passes into one Triton kernel, eliminating the intermediate write and read of the gated output. We retain the BF16 rounding before addition, so results are bit-identical for all non-NaN values.

\subsection{Expert-Parallel Serving Adapters}
\label{app:ep-serving}

Both adapters of Section~\ref{sec:ep-inference} pass the mixture weights computed on the source device unchanged to the expert-parallel backend and keep the model's shared expert and final reduction.

\begin{figure}[tbp]
\centering
\includegraphics[width=\textwidth,
  alt={Both buffers reserve 24 rows. With placeholders, activation and quantization process all 24. With real counts, they process two rows for the first expert, one for the second and none for the third.}]{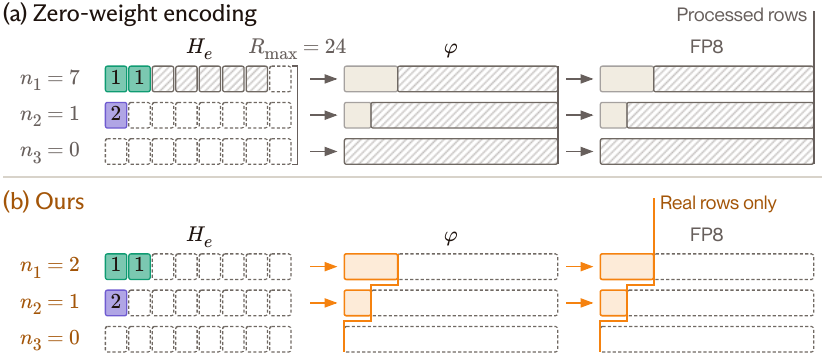}
\caption{Expert-parallel serving over DeepEP. Both panels reserve three eight-row expert regions ($R_{\max}=24$); stepped boundaries mark the processed row extents. (a) Under the zero-weight encoding, experts receive $(n_1,n_2,n_3)=(7,1,0)$ rows, including five null placeholders (hatched in $H_e$). Activation $\varphi$ and FP8 quantization process the full capacity; their hatching marks processed rows without real routes. (b) Our adapter sends only real routes, leaving counts $(2,1,0)$ that bound activation, quantization and the expert GEMMs without changing reserved capacity.}
\label{fig:receive-counts}
\end{figure}

\paragraph{DeepEP transport with real-row experts.} A simple way to serve null routing over DeepEP is to map each null choice to a valid expert with zero weight; this is numerically correct, but placeholder rows are still dispatched and computed. We instead encode each null assignment with DeepEP's invalid expert ID, so it is never sent (Figure~\ref{fig:receive-counts}). We extend vLLM's preparation and batched Triton expert kernels to use DeepEP's receive count of each expert as the real-row bound for activation, quantization and expert GEMMs, which removes sweeps over the full receive capacity. A standard MoE also gains from this, because its per-expert counts vary too; under null routing the gain is larger, because the receive capacity is sized for $TK$ routes while only $R$ arrive.

\paragraph{MegaMoE with fused communication.} DeepGEMM's MegaMoE dispatches tokens, computes experts and combines outputs in one runtime \citep{zhao2025deepgemm}. On Hopper GPUs, it runs two fused kernels: the first dispatches tokens and computes the gate and up projections and the activation, and the second computes the down projection and combines the results. Its dispatch already skips negative expert IDs, and its combination masks their slots, so null assignments need no kernel changes, and we use the public kernels unchanged. However, the version of vLLM we use has no MegaMoE backend, and MegaMoE expects each device to dispatch only its own tokens, as under data-parallel attention, whereas tensor-parallel attention leaves every token on all devices. Our adapter adds MegaMoE to vLLM as an opt-in backend for routed experts in block FP8.

To limit peak memory during loading, each device converts its experts to the MegaMoE weight layout one layer at a time and frees the original gate and up weights before converting the next layer. Because the layers run in sequence, they reuse one symmetric-memory workspace rather than reserving a separate buffer per layer.

If every device dispatched its full copy of the tokens, each real route would run once per device. We instead assign each device a disjoint, contiguous slice of token rows and pad the slices to a common shape for the collective. Each device quantizes its slice to FP8 with vLLM's fused quantizer, using one scale per 128 elements. It passes the original mixture weights and $K$ expert IDs per token to MegaMoE, marking null assignments with $-1$ so they never enter dispatch. An all-gather restores the full routed output on each device, allowing vLLM to run the shared expert and tensor-parallel reduction unchanged. The forward pass needs no host synchronization, so it can run inside CUDA graphs. The study with a fixed null fraction uses this path (Figure~\ref{exp:full-model-serving}a; Appendix~\ref{app:fixed-null}).

\clearpage
\section{Experimental Setup and Reproducibility}
\label{app:experimental-setup}

\subsection{Model and Conversion}

\subsubsection{Base Checkpoint}

The full-model training studies originate from the public \path{Qwen/Qwen3.6-35B-A3B} checkpoint, revision \path{995ad96eacd98c81ed38be0c5b274b04031597b0}.\footnote{\url{https://huggingface.co/Qwen/Qwen3.6-35B-A3B/tree/995ad96eacd98c81ed38be0c5b274b04031597b0}.}

\subsubsection{Router Initialization Conditions}

The initialization conditions are the coordinatewise mean of the 256 real router rows (computed in FP32), the coordinatewise median ($\tau=0.5$), a random added null row, the zero row, and the coordinatewise minimum ($\tau=0$) multiplied by either $0.5$ or $4$. Calibrated initialization uses $K_\star=6$ in the $q_\star=0.5$ cohort and $K_\star=2$ in the $q_\star=0.75$ cohort. We fit the null row using inputs from the training distribution, following the procedure in Appendix~\ref{app:calibration}.

\subsection{Training Data, Optimization and Parallelism}

\subsubsection{Training Data}

All training uses an unreleased midtraining mixture of public and internal multimodal datasets.

\subsubsection{Training Settings}

Table~\ref{tab:training-setup} lists the full-model training settings. Implementation details are in Appendix~\ref{app:optimizations}.

\begin{table}[htbp]
\centering
\caption{Full-model training setup.}
\label{tab:training-setup}
\small
\begin{tabular}{@{}>{\raggedright\arraybackslash}p{0.19\textwidth}*{4}{>{\raggedright\arraybackslash}p{0.17\textwidth}}@{}}
\toprule
 & \multicolumn{2}{c}{Initialization} & \multicolumn{2}{c}{Continuation} \\
\cmidrule(lr){2-3}\cmidrule(l){4-5}
 & $q_\star=0.5$ & $q_\star=0.75$ & Eager & Compiled \\
\midrule
Runs per arm & \multicolumn{4}{c}{1} \\
Optimizer updates & \multicolumn{4}{c}{1,000} \\
GPUs & \multicolumn{4}{c}{16 H100} \\
Tokens per device & \multicolumn{4}{c}{32,768 (one sequence)} \\
Global batch & \multicolumn{4}{c}{16 sequences, 524,288 tokens} \\
Tokens per arm & \multicolumn{4}{c}{524.288M} \\
\midrule
Parallelism & full sharding 16, no expert parallelism, 2 nodes $\times$ 8 & --- & no expert parallelism & 8-device expert-parallel groups \\
Optimizer & \multicolumn{4}{c}{fused AdamW, $\beta=(0.9,0.95)$, $\epsilon=10^{-8}$} \\
Weight decay & --- & --- & --- & 0.1, excluding bias, embedding and normalization \\
Peak learning rate & $5\times10^{-6}$ & --- & --- & $5\times10^{-6}$ \\
Schedule & \multicolumn{4}{c}{400 warmup, 600 decay} \\
Gradient-norm clipping & \multicolumn{4}{c}{1} \\
$\lambda_{\mathrm{bal}}$, $\lambda_z$ & 0.02, 0.001 & --- & --- & 0.02, 0.001 \\
Seed & \multicolumn{4}{c}{1997} \\
\bottomrule
\end{tabular}
\end{table}

\subsection{Layer Benchmarks}

\subsubsection{Implementation Ablation}
\label{app:ablation-setup}

The implementation ablation times one MoE layer on one H100 80GB, without expert parallelism, with $d=2{,}048$, $h=512$, $E=256$, $M=256$, $K=8$ and one learned-gated shared expert. Weight initialization uses seed 4711 and normal standard deviation 0.02; we use input seeds 1701 and 2701 and run each configuration in two independently started allocations, which gives four settings. $T$ counts the tokens of one layer call. In training, we use $T\in\{32,1024,4096,8192,16384,32768\}$ and time the complete layer, the shared expert, loss calculation and the full backward, without optimizer updates. We compile these as one graph and replay it with CUDA Graphs. In serving, we use $T\in\{1,16,256,4096,16384\}$ and time the forward pass of the complete layer (router, FP8 input quantization, routed and shared experts, and combine), which we warm up and replay with CUDA Graphs. FP8 uses E4M3FN weights in $128\times128$ blocks.

Six routing layouts fix the real routes of each token: (i) $K$; (ii) $\lfloor K/2\rfloor$; (iii) one; (iv) none; (v) none for half the tokens and $K$ for the rest; (vi) $0,1,\min(2,K),K$ in turn. With $K=8$, layouts (ii) and (iii) give 50\% and 87.5\% null assignments, respectively. Layouts that coincide for a given $K$ and $T$ are timed once. Each setting runs 20 warmups and then alternates the compared rows in 24 to 30 balanced rounds; each round times one window of five graph replays per row with CUDA events.

\subsubsection{Shape Sweep}

The shape sweep repeats the last row of each ablation on 82 layer shapes with the protocol above, at $T\in\{1,16,256,4096,16384\}$ in all three modes and against the zero-expert reference with $M=E$. Each shape keeps SwiGLU experts and one learned-gated shared expert of width $h$. Shapes named after public models take only $d$, $h$, $E$ and $K$ from them. If a shape fails a numerical check or does not fit, we report no timings for it in that mode and substitute none. FP8 does not support $d=h=2{,}880$. Training does not fit Kimi-K2 or $h=8{,}192$ on one H100, and five shapes with $d=2{,}048$ and $h=512$ ($K=16$ with $E\in\{32,64,128,160\}$, and $E=32$ with $K=10$) exceed the BF16 gradient tolerance.
Of the 82 planned shapes, 82 qualify in BF16 serving, 80 in FP8 serving and 75 in training. Restricting to $K\ge2$ leaves 73, 71 and 66 shapes, respectively.

\subsubsection{BF16 Inference Layer}

The BF16 serving ablation in Table~\ref{tab:ablation-payoff} starts from vLLM's Triton fused MoE with null IDs mapped to the invalid expert ID $-1$. Note that this baseline already skips null rows in the expert GEMMs.

\subsection{Resident Replay and Profiling}
\label{app:replay}

\subsubsection{Replay Design}

We time full-model training steps with two implementations that support null routing, the null-aware baseline of Section~\ref{exp:training} and our implementation. For each, we enable null routing in one configuration and suppress null choices in the other. In a single allocation, we run the four configurations in one order and then in reverse order, for two starts per configuration and eight starts in total. Each start loads the same trained model, initializes a fresh optimizer, resets seed 1997, performs 20 warmup updates and measures 25 further updates. Warmup updates change both model and optimizer state before measurement.

\subsubsection{Replay Data and Timing}

The replay uses 16 distinct data-source ranks and four prepacked batches per rank. Each batch contains 32,768 input tokens after the one-token shift for next-token prediction. Payloads reside in pinned host memory before timing. We time the whole window by host wall clock between CUDA synchronizations; it includes host-to-device copies, model forward and loss, backward, gradient synchronization, clipping, optimizer/scheduler updates and native bookkeeping. It excludes checkpoint loading, initial host replay loading, warmup and initial compilation. A start's step time is its maximum rank duration divided by 25; a cell's estimate is the arithmetic mean of its two start-level step times. Ranks and individual updates are not independent repetitions.

\subsection{Serving and Input Workloads}

\subsubsection{FP8 Serving}

The FP8 serving study uses an FP8 checkpoint with $M=256$. It uses 13 prepared long prompts of approximately 16K tokens, one generated token, 104 requests per pass and four rotations across GPUs. The implementation comparison holds the null-routing policy fixed at concurrency 16; the separate policy comparison holds the implementation fixed. Null-enabled and suppressed conditions use exports with null-score offsets zero and $-10^4$, respectively.

\subsubsection{Modality Allocation}

We analyze approximately 10,000 requests across 21 multimodal tasks, including 7,491 image/text requests and 2,144 video requests. OCR-task image allocation refers to the full image-patch spans of those tasks, not to isolated text regions within images.

\subsubsection{Media Reuse}

To simulate repeated queries about the same images, we present five distinct images in a fixed order and ask about their objects, dominant colors and backgrounds. Each input has 16,170 tokens: 16,150 visual and 20 nonvisual. Fresh and reused embeddings are each tested with null routing allowed and suppressed using the null-bias control, giving 12 cells across the three questions. Each cell has two warmup rounds and five retained samples, with one generated token per request.

For each request, we take the maximum over ranks of the CUDA interval from worker preprocessing entry to language-model forward completion. It includes embedding fusion and intervening work, not earlier preparation/tokenization or later logits/sampling; we report the median.

\subsubsection{Long-Context Prefill}

The long-context workload uses a checkpoint with null experts enabled ($E=256$, $M=256$, $K=8$). We run it in BF16 precision with tensor parallelism two on two H100s. Data parallelism and request concurrency are one, and the chunked-prefill token budget is 16,384. It repeats one video question with 20 retained requests per policy at each context. Targets of 32,768, 131,072, 262,144, 524,288 and 1,000,000 tokens correspond to actual input lengths 32,494, 130,521, 261,822, 523,524 and 999,265, respectively. Route counts, FFN timing and prefill timing come from the same requests after excluded warmup: each request records its real routes, the CUDA kernel time of every FFN layer and prefill chunk on each GPU, and its engine prefill time from scheduling to first token. FFN time saved is the difference of 20-request medians on each GPU, averaged over the two GPUs; prefill intervals are 95\% percentile-bootstrap intervals of the difference of medians.

\subsubsection{Fixed Null Fraction}
\label{app:fixed-null}

This study serves the public Qwen3.6-35B-A3B and Qwen3.5-397B-A17B checkpoints without null-routing training, with vLLM 0.27.1 on eight H100s. Routed experts are in FP8 and the remaining layers in BF16; for Qwen3.6-35B-A3B we use the official FP8 routed experts with the BF16 non-routed weights and mean-initialized null rows. Attention, dense and shared-expert layers use tensor parallelism eight; the routed experts use expert parallelism eight, with 32 of 256 (35B) or 64 of 512 (397B) complete experts per GPU. The models route each token to $K=8$ and $K=10$ experts, respectively. Nulls are forced in every token and every MoE layer: each token keeps its $K$, $K/2$ or 0 highest-scoring real experts (0\%, 50\% and 100\% null), the null slots get zero weight, and the weights of the remaining real experts are renormalized to sum to one. The reference is our MegaMoE path with all real routes, compiled with CUDA graphs. Each request is one fixed prompt of 16,384 tokens, followed by one output token. The reported value is the median warmed end-to-end generation time over 32 retained requests per configuration; model loading and eight warmup requests are excluded. All six configurations ran in one allocation on the same node.

We add the public Qwen3.5-122B-A10B checkpoint ($E=256$, $K=8$) and five checkpoints with random weights, which we time only: Qwen3-VL-30B-A3B and Qwen3-VL-235B-A22B ($E=128$, $K=8$, no shared expert), Qwen3-Next-80B-A3B ($E=512$, $K=10$), and two synthetic models with the Qwen3.5 MoE architecture, $E=256$ and $K=8$: 6.2B parameters with $d=1{,}024$, $h=256$ and 24 layers, and 62.5B parameters with $d=3{,}072$, $h=512$ and 48 layers. Each of these models ran in its own allocation with the same vLLM version, parallelism, FP8 routed experts, null forcing and request protocol as above. Table~\ref{tab:fixed-null} gives the medians of all eight models.

\subsection{Metrics and Aggregation}

\subsubsection{Loss and Routing}

For each layer, mean real routes are $T^{-1}\sum_tK_t$ and null fraction is $q=1-R/(TK)$, using the notation of Table~\ref{tab:notation}. Reported layer averages exclude the shared expert. The all-null token--layer fraction is the layer mean of $T^{-1}\sum_t\mathbf{1}\{K_t=0\}$; it is not the null-assignment fraction and does not imply skipping the transformer block.

\subsubsection{Training Throughput and Elapsed Time}

Aggregate training throughput is the number of input tokens (including padding) processed per second across all GPUs. Loss curves show wall time since each run's first recorded NTP loss, including subsequent data loading, logging and GPU work.

\subsubsection{Serving and Modality Aggregation}

At concurrency 16, we compare FP8 implementations by taking the ratio of median pass throughputs in each of four rounds. We report the geometric mean of these ratios. For modality allocation, we compute each token's null fraction by dividing its number of null assignments by $40K=320$ selections.

\subsubsection{Expert Profiling}

For expert profiling, we sum the durations of the identified routed-FFN kernels over the three captured updates on each device, divide by three, and average over devices. Forward durations include recomputation. Expert-active time measures the union of expert-kernel intervals across streams. We report this time as a fraction of the total observed GPU span, including idle periods. Expert/NCCL overlap is the fraction of expert-active time during which NCCL kernels execute concurrently. We compute both fractions per device before averaging. They do not sum across streams or devices and are not whole-step wall fractions.

\subsubsection{Prefill Metrics}

Avoided prefill applications are the difference between the null-suppressed and null-enabled real-route counts, summed over all routed layers for matched input and prefill phase. They count expert-token applications, not kernel launches or FLOPs. For each long-context policy, engine prefill time is the monotonic first-token timestamp minus the scheduler-admission timestamp. Saved seconds are the difference between the two 20-request cohort medians, not a median of paired-request differences.

\subsection{Hardware, Software and Compute}

Training experiments use PyTorch 2.13.0 with CUDA 13.0, Triton 3.7.1, SonicMoE 0.1.2.post1 and MoonEP 0.0.1. Inference experiments use vLLM 0.27.1. All experiments run on H100 80GB HBM3 GPUs. Each experiment uses a single GPU unless stated otherwise.

\subsection{Code and Artifact Availability}

Our companion library, \href{https://github.com/perceptron-ai-inc/nuxs}{NuXS}, implements the null-cycling methods and optimized training and inference kernels described in this paper.

\clearpage
\section{Additional Results}
\label{app:additional-results}

This appendix holds figures and tables that support Section~\ref{exp:experiments-draft}.

\subsection{Initialization}
\label{app:initialization-results}

\begin{figure}[tbp]
\centering
\includegraphics[width=\textwidth,
  alt={Heatmaps show real routes appearing across layers early with calibration and scaled minimum. The zero baseline stays almost entirely null for several hundred steps, then deeper layers regain real routes first.}]{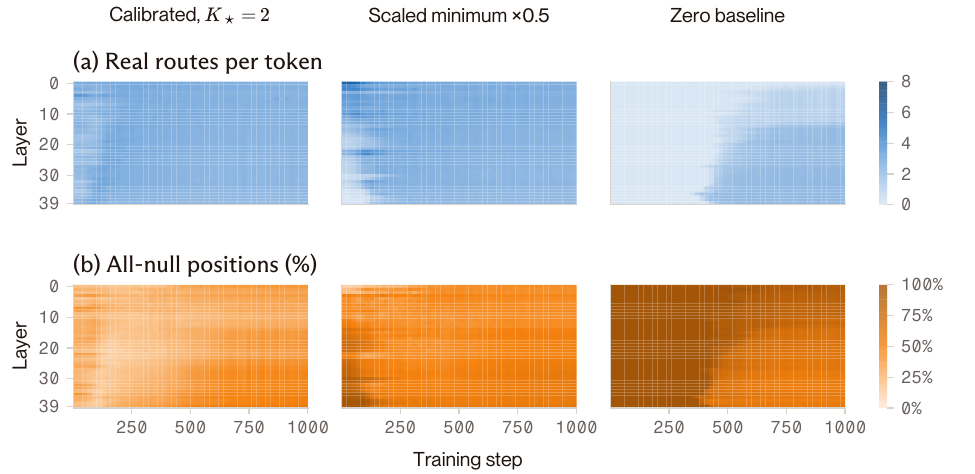}
\caption{Allocation across the 40 layers with $M=768$, in non-overlapping 20-step bins, for calibration ($K_\star=2$), scaled minimum $\times0.5$ and the zero baseline (columns). (a) Mean real routes per token, excluding the shared expert. (b) Fraction of token--layer positions with no real route, which differs from the null fraction $q$. Color scales are shared across runs; scaled minimum $\times4$ is not shown.}
\label{exp:allocation-across-layers}
\end{figure}

Table~\ref{tab:init-results} gives the $q_\star=0.5$ cohort. Table~\ref{exp:initialization-results} and Figure~\ref{exp:allocation-across-layers} give the end-of-run values and the per-layer allocation of the $q_\star=0.75$ cohort of Section~\ref{exp:initialization}.

\begin{table}[tbp]
\centering
\small
\caption{Null-row initializations on the 35B MoE ($E=256$, $K=8$, $M=256$, so balancing drives $q$ toward $0.5$, or 4 real routes per token). Real routes are averaged over tokens and layers in the given window of training steps. All-null is the fraction of token--layer positions with no real route over the last 100 steps. NTP loss averages the last 100 steps. Calibration targets $K_\star=6$.}
\label{tab:init-results}
\begin{tabular}{@{}lrrrrr@{}}
\toprule
& \multicolumn{3}{c}{Real routes per token} & & \\
\cmidrule(lr){2-4}
Initialization of $u$ & steps 1--100 & 1--1000 & 901--1000 & All-null & NTP loss \\
\midrule
Mean & 8.000 & 5.273 & 4.120 & 35.4\% & 0.4578 \\
Median ($\tau=0.5$) & 7.999 & 5.139 & 4.124 & 29.7\% & 0.4577 \\
Calibrated, $K_\star=6$ & 5.223 & 4.234 & 4.081 & 12.4\% & 0.4699 \\
Random baseline & 0.004 & 3.134 & 4.099 & 34.7\% & 0.8133 \\
\bottomrule
\end{tabular}
\end{table}

\begin{table}[tbp]
\centering
\small
\caption{Initialization with $M=768$ ($q_\star=0.75$). Both columns average steps 901--1000; real routes exclude the shared expert.}
\label{exp:initialization-results}
\begin{tabular}{@{}lrr@{}}
\toprule
Initialization of $u$ & NTP loss & Real routes per token \\
\midrule
Calibrated, $K_\star=2$ & 0.487671 & 2.3038 \\
Scaled minimum, $\times4$ & 0.510173 & 2.5726 \\
Scaled minimum, $\times0.5$ & 0.667996 & 2.3479 \\
Zero baseline & 0.896370 & 1.6185 \\
\bottomrule
\end{tabular}
\end{table}

\subsection{Layer-Level Results}
\label{app:layer-results}

\subsubsection{Implementation Ablations}
\label{app:foundation-ablations}

We start from a zero-expert reference that computes the same null-routed layer without our optimizations: the router computes all $E+M$ logits, PyTorch performs the softmax and top-$K$ selection, and every null assignment runs through the expert GEMMs on one additional expert whose weights are fixed at zero. We then add one change at a time until the layer matches our final implementation (Figure~\ref{exp:ablation} and Table~\ref{tab:ablation-payoff}). All steps use the same weights, inputs and selected experts; Appendix~\ref{app:ablation-setup} gives the protocol.

\begin{table}[tbp]
\centering
\footnotesize
\caption{All rows of the implementation ablation (Figure~\ref{exp:ablation}), plus the BF16 serving layer, which starts from our vLLM layer that already skips null rows. \emph{ms}: latency with 50\% null assignments at 16K tokens. \emph{Total}: latency saved with 50\% null assignments relative to the first row of the lane at 16K tokens, in \%. \emph{Null}: latency saved by 50\% null assignments relative to all real routes on the same row, in \%, at the token counts $T$ given in each lane's first line. Rows are cumulative, so each row's effect depends on the rows above.}
\label{tab:ablation-payoff}
\begin{tabular}{@{}lrrrrrrrr@{}}
\toprule
& \multicolumn{2}{c}{16K tokens} & \multicolumn{6}{c}{Null at $T$ tokens} \\
\cmidrule(lr){2-3}\cmidrule(l){4-9}
Row & ms & Total & & & & & & \\
\midrule
\emph{BF16 training} &  &  & \emph{32} & \emph{1K} & \emph{4K} & \emph{8K} & \emph{16K} & \emph{32K} \\
Zero-expert reference & 8.18 & 0.0 & 28.6 & $-$6.1 & $-$19.9 & $-$26.3 & $-$7.2 & $-$8.5 \\
+ Skip null rows (PyTorch) & 5.62 & 31.3 & 23.4 & 0.9 & 2.3 & 5.9 & 25.5 & 29.8 \\
+ Real-route metadata kernel & 5.48 & 33.0 & 24.9 & 1.0 & 2.2 & 5.5 & 25.9 & 29.9 \\
+ Single null logit ($E{+}1$ rows) & 5.46 & 33.3 & 25.2 & 1.3 & 2.6 & 5.8 & 26.0 & 30.0 \\
+ Handwritten router backward & 5.46 & 33.3 & 25.0 & 0.9 & 2.5 & 6.3 & 26.0 & 30.0 \\
+ \begin{tabular}[t]{@{}l@{}}Reduced top-$K$ candidates\\and shared null normalization\end{tabular} & 5.16 & 36.9 & 24.0 & 1.2 & 2.7 & 6.3 & 26.9 & 31.2 \\
+ Fused router, losses, backward & 5.32 & 35.0 & 24.0 & 1.4 & 3.3 & 7.8 & 27.7 & 31.4 \\
+ Fused top-$K$, packed logits & 5.11 & 37.6 & 25.1 & 1.3 & 3.6 & 7.8 & 28.5 & 32.4 \\
+ Aligned router & 4.83 & 40.9 & 25.2 & 1.1 & 3.4 & 7.8 & 29.5 & 34.0 \\
+ Fused routing and statistics & 4.81 & 41.2 & 24.0 & 1.3 & 3.2 & 8.3 & 30.1 & 34.0 \\
+ Metadata under static $R_{\max}$ & 4.80 & 41.4 & 24.4 & 1.4 & 3.2 & 8.3 & 30.5 & 34.5 \\
+ Single survivor, compact gradient & 4.78 & 41.6 & 25.0 & 1.0 & 3.4 & 8.3 & 30.8 & 34.4 \\
+ Router tiles set by $T$ & 4.72 & 42.4 & 25.5 & 1.4 & 3.4 & 7.9 & 30.9 & 34.9 \\
+ Gathered loads skip idle slots & 4.68 & 42.7 & 21.9 & 2.7 & 7.4 & 14.9 & 30.6 & 35.2 \\
\midrule
\emph{FP8 serving} &  &  & \emph{1} & \emph{16} & \emph{256} & \emph{4K} & \emph{16K} &  \\
Zero-expert reference & 3.32 & 0.0 & 2.0 & 22.9 & 28.2 & 1.1 & $-$1.5 &  \\
+ Single null logit ($E{+}1$ rows) & 3.69 & $-$11.1 & 1.0 & 22.3 & 27.3 & 1.2 & $-$1.3 &  \\
+ Selection without null copies & 3.09 & 7.0 & $-$1.9 & 28.5 & 32.1 & 0.8 & $-$2.2 &  \\
+ Skip null rows (invalid IDs) & 2.44 & 26.4 & $-$0.2 & 31.5 & 35.9 & 19.9 & 19.3 &  \\
+ Remove zero expert & 2.44 & 26.5 & $-$2.0 & 31.4 & 34.8 & 20.0 & 19.3 &  \\
+ Null-excluding alignment & 2.15 & 35.1 & 0.1 & 32.9 & 37.9 & 29.3 & 29.2 &  \\
+ Fused SiLU, FP8 quantization & 1.96 & 40.9 & 3.1 & 33.8 & 38.8 & 31.9 & 32.2 &  \\
+ Real-row FP8 producer & 1.95 & 41.3 & 2.6 & 33.5 & 38.8 & 32.4 & 32.6 &  \\
+ Router padded to multiple of 8 & 1.70 & 48.8 & 3.2 & 34.0 & 39.3 & 35.4 & 35.6 &  \\
+ Gated shared+routed combine & 1.61 & 51.4 & 0.3 & 34.1 & 39.6 & 36.4 & 36.9 &  \\
+ One activation program per token & 1.59 & 52.0 & 3.8 & 34.1 & 39.6 & 36.7 & 37.2 &  \\
+ Parallel alignment & 1.54 & 53.6 & 0.7 & 34.4 & 39.6 & 36.9 & 38.0 &  \\
+ Persistent expert GEMM grid & 1.52 & 54.1 & 2.2 & 34.1 & 39.6 & 37.8 & 39.0 &  \\
\midrule
\emph{BF16 serving} &  &  & \emph{1} & \emph{16} & \emph{256} & \emph{4K} & \emph{16K} &  \\
Null-aware vLLM layer & 1.75 & 0.0 & 21.6 & 39.5 & 42.8 & 35.0 & 35.7 &  \\
+ Router padded to multiple of 8 & 1.50 & 14.4 & 21.3 & 39.3 & 43.2 & 38.1 & 39.0 &  \\
+ Gated shared+routed combine & 1.41 & 19.5 & 21.5 & 39.7 & 43.5 & 39.0 & 40.4 &  \\
+ Parallel alignment & 1.38 & 21.1 & 22.3 & 39.8 & 43.6 & 39.3 & 40.8 &  \\
\bottomrule
\end{tabular}
\end{table}

In training, skipping null rows gives the largest saving, 31.3\% at 16K tokens with 50\% null assignments. Fusing the router, losses and backward increases layer time by 3.0\% there; the subsequent top-$K$ fusion recovers that time. The last row is faster than the zero-expert reference in all 36 settings; its total saving grows with the null fraction and the number of tokens. At 16K tokens it reaches 42.7\%, 59.2\% and 71.3\% with 50\%, 87.5\% and all null assignments; at 32K tokens, 44.7\% and 64.2\% with 50\% and 87.5\%.

In FP8, expanding the shared null logit back to $E+M$ columns for PyTorch routing increases latency by 11.1\% relative to the zero-expert reference. Selecting real experts directly against the shared null logit reduces latency by 16.3\%, and skipping null rows using invalid expert IDs reduces it by a further 20.9\%. The last row is faster than the zero-expert reference in all 30 settings.

\subsubsection{Shape Sweep}
\label{app:shape-sweep}

The inferred cost of Figure~\ref{fig:sweep-training}a is the layer time of each route case minus the all-null time at the same shape and token count, divided by the number of experts that receive rows and by the size of one expert's weights (1,585 points over shapes, token counts and route cases). The subtraction cancels costs shared by all cases, including the router, the shared expert, the losses and the weight-gradient writes for every expert. The weight-gradient GEMMs still write every expert's gradient (the term $E\Delta_W$ in Eq.~\eqref{eq:train-time}), which limits the saving at the smallest loads: in a per-kernel profile at 32 tokens, these GEMMs took the same time with half or all routes real, while the forward and input-gradient GEMMs took 38\% and 32\% less time.

Between 2 and 64 rows per expert in the balanced sweep, halving the routes removes rows but no blocks, so only $Q_{\mathrm{route}}$ shrinks in Eq.~\eqref{eq:train-time}. At higher loads, null assignments can eliminate whole blocks. Once $R/E$ exceeds $n^\star$, the weight-gradient GEMMs also scale with $R$.

We predict layer time by summing the modeled times of individual kernels; Eq.~\eqref{eq:train-time} is a reduction of this model. For each kernel we count input and output bytes and FLOPs, using the H100 SXM bandwidth and dense BF16 throughput (3.35\,TB/s and 989\,TFLOP/s) \citep{nvidia2026h100}. We assume $b=256$, one full weight read per block and a launch cost of 1.3\,\textmu s per kernel, based on the H100 CUDA Graph microbenchmark of \citet{spector2025bubbles}. Without fitted parameters, the model predicts the 330 measured shares with Pearson $r=0.985$ and an RMSE of 5.1 percentage points. Its latencies are 85\% of the measured ones (median). We developed the model on this sweep, so this is not a held-out test. Figure~\ref{fig:sweep-training}a and the model assume the cyclic expert assignment documented for the benchmark inputs; we did not check the assignment for each input seed.

\begin{figure}[tbp]
\centering
\includegraphics[width=\textwidth,
  alt={At 256 tokens, serving generally saves less latency as the expert count grows. At 16K tokens, most serving configurations save about half. Training savings tend to increase with more routes per token.}]{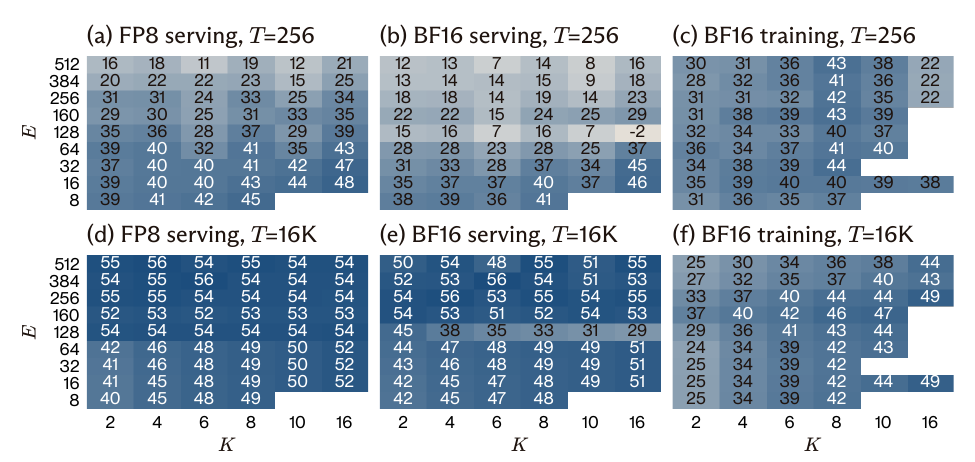}
\caption{Latency saved by our final layer over the zero-expert reference (\%) with 50\% null assignments, across the number of experts $E$ and routes per token $K$ at $d=2{,}048$ and $h=512$, at 256 (top) and 16K tokens (bottom). Blank cells have $K>E$ or fail the gradient check in training ($K=16$ with $32\le E\le160$, and $E=32$ with $K=10$).}
\label{fig:sweep-ek}
\end{figure}

Figure~\ref{fig:sweep-ek} shows how savings vary with the number of experts $E$ and routes per token $K$. Table~\ref{tab:sweep-published} lists the public model shapes.

Across 75 layer shapes in training, our implementation is faster than the zero-expert reference in 1,958 of 1,960 configurations, with a median saving of 30.1\%. In serving, our layers are faster than the zero-expert reference in 2,100 of 2,100 configurations over 80 layer shapes in FP8 and 2,140 of 2,156 over 82 in BF16, with median savings of 46.2\% and 43.6\%. In BF16 serving, latency increases in 16 configurations, by up to 32.2\% at $E=128$, $K=16$, 16K tokens and all real routes.

\begin{table}[tbp]
\centering
\small
\caption{Shapes of public models in the shape sweep at 16K tokens, in \%. \emph{Total}: latency saved by our final layer over the zero-expert reference with 50\% null assignments. \emph{Null}: latency saved by 50\% null assignments over all real routes on our final layer. Each shape takes only $d$, $h$, $E$ and $K$ from the model, with one gated shared expert of width $h$ and $M=E$; we do not reproduce activations, router grouping or scales. Dashes mark shapes that FP8 does not support ($d=h=2{,}880$) or that do not fit training on one H100.}
\label{tab:sweep-published}
\begin{tabular}{@{}lrrrrrrrrrr@{}}
\toprule
& & & & & \multicolumn{2}{c}{FP8 serving} & \multicolumn{2}{c}{BF16 serving} & \multicolumn{2}{c}{BF16 training} \\
\cmidrule(lr){6-7}\cmidrule(lr){8-9}\cmidrule(l){10-11}
Model & $d$ & $h$ & $E$ & $K$ & Total & Null & Total & Null & Total & Null \\
\midrule
Mixtral-8x7B & 4096 & 14336 & 8 & 2 & 35.2 & 35.0 & 34.6 & 36.9 & 27.7 & 32.6 \\
gpt-oss-20b & 2880 & 2880 & 32 & 4 & --- & --- & 45.4 & 42.5 & 31.3 & 35.9 \\
DeepSeek-V2-Lite & 2048 & 1408 & 64 & 6 & 48.1 & 39.3 & 48.3 & 43.0 & 38.4 & 39.0 \\
OLMoE-1B-7B & 2048 & 1024 & 64 & 8 & 49.4 & 40.9 & 49.1 & 44.7 & 39.6 & 40.6 \\
Qwen3-30B-A3B & 2048 & 768 & 128 & 8 & 52.3 & 40.8 & 53.8 & 43.1 & 40.5 & 36.7 \\
gpt-oss-120b & 2880 & 2880 & 128 & 4 & --- & --- & 49.6 & 43.9 & 24.1 & 25.2 \\
Qwen3-235B-A22B & 4096 & 1536 & 128 & 8 & 48.6 & 44.5 & 50.4 & 46.1 & 35.7 & 38.9 \\
GLM-4.5 & 5120 & 1536 & 160 & 8 & 46.8 & 45.0 & 46.5 & 46.7 & 31.9 & 36.6 \\
Qwen3.6-35B-A3B & 2048 & 512 & 256 & 8 & 54.1 & 39.2 & 54.9 & 40.4 & 43.7 & 29.7 \\
DeepSeek-V3 & 7168 & 2048 & 256 & 8 & 45.6 & 44.7 & 46.5 & 46.3 & 28.1 & 31.7 \\
Kimi-K2 & 7168 & 2048 & 384 & 8 & 42.2 & 44.6 & 44.0 & 46.0 & --- & --- \\
Qwen3-Next-80B-A3B & 2048 & 512 & 512 & 10 & 54.5 & 37.4 & 50.7 & 37.1 & 37.8 & 32.0 \\
\bottomrule
\end{tabular}
\end{table}

\subsection{Full-Model Results}
\label{app:full-model}

\subsubsection{Continued Training}
\label{app:continued-training}

\begin{figure}[tbp]
\centering
\includegraphics[width=\textwidth,
  alt={Null routing tracks the NTP loss of all-real top-8, with throughput between top-8 and fixed top-4. Its null fraction rises from about 9 percent to nearly half and then levels off.}]{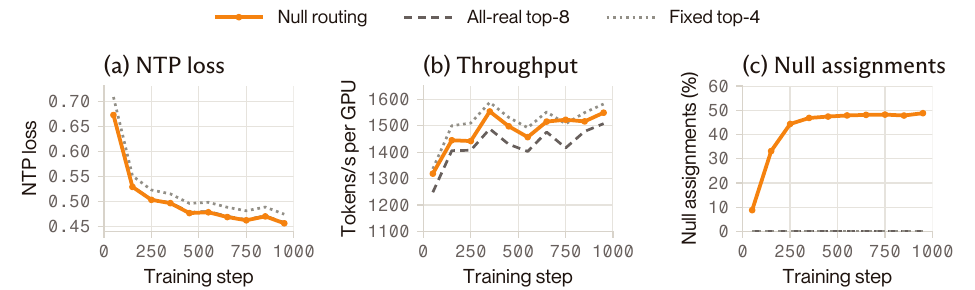}
\caption{Eager training (Table~\ref{exp:continuation-results}), in non-overlapping 100-step averages: (a) NTP loss, (b) per-GPU training throughput (tokens/s), including data loading, and (c) null fraction $q$.}
\label{exp:training-dynamics}
\end{figure}

\begin{figure}[tbp]
\centering
\includegraphics[width=\textwidth,
  alt={All three loss curves fall steeply, then flatten near 0.5. Null routing and all-real top-8 nearly overlap whether plotted against steps or elapsed time. Fixed top-4 stays slightly higher.}]{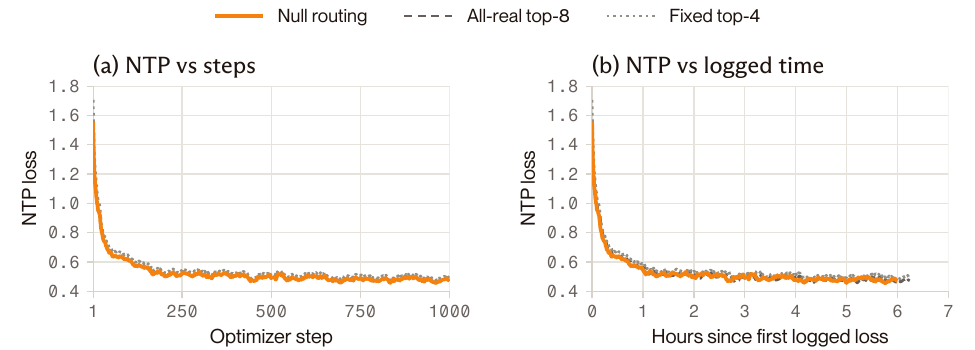}
\caption{Compiled expert-parallel cohort of Table~\ref{exp:continuation-results}: NTP loss against (a) optimizer step and (b) logged wall time. Each curve shows, at each of the 1,000 steps, the trailing 20-step mean of the per-step loss.}
\label{exp:training-ntp-time}
\end{figure}

We train a null-cycled model for 1,000 steps and compare it with two baselines excluding null choices: standard top-8 and top-4 variants. Null routing and all-real top-8 reach similar late losses that beat the top-4 baseline (Table~\ref{exp:continuation-results}). Relative to the top-8 baseline, the null-routing run has 3.87\% higher training throughput without expert parallelism and 3.99\% higher with it. Figures~\ref{exp:training-dynamics} and~\ref{exp:training-ntp-time} show the training trajectories.

\begin{table}[tbp]
\centering
\small
\caption{Continued training with and without null choices, in two separate execution cohorts. NTP loss and real routes average steps 901--1000; the baselines' route counts are fixed by configuration. Aggregate training throughput covers steps 6--999 across all 16 GPUs.}
\label{exp:continuation-results}
\begin{tabular}{@{}lrrr@{}}
\toprule
Arm & NTP loss & Real routes per token & Training throughput (tokens/s) \\
\midrule
\multicolumn{4}{@{}l}{\textit{Without expert parallelism, eager}} \\
All-real top-8 & 0.457164 & 8 & 21,499.8 \\
Fixed top-4 & 0.474197 & 4 & 22,790.8 \\
Null routing & 0.456108 & 4.0949 & 22,330.8 \\
\midrule
\multicolumn{4}{@{}l}{\textit{Expert-parallel (MoonEP), compiled}} \\
All-real top-8 & 0.472773 & 8 & 23,381.6 \\
Fixed top-4 & 0.492343 & 4 & 23,329.0 \\
Null routing & 0.472618 & 4.1497 & 24,313.3 \\
\bottomrule
\end{tabular}
\end{table}

\subsubsection{Routed-Expert Profile}
\label{app:expert-profile}

To measure how much GPU time the routed experts occupy, we capture three steps per policy with our implementation (Table~\ref{exp:expert-profile}). Null routing cuts the routed experts' kernel time by 42.7\%, but routed-expert kernels are active for only 13.91\% of the GPU span with all real routes and 8.17\% with null routing. During 75.74\% and 77.68\% of that active time, NCCL kernels for FSDP communication run concurrently. Kernel time follows the real routes: null routing keeps about half of the eight real routes per token and removes nearly half of the routed experts' total kernel time. Thus, the full-model reduction is smaller because routed experts account for only part of each training step.

\begin{table}[tbp]
\centering
\small
\caption{Profiled GPU activity of routed-expert kernels with our implementation without expert parallelism. Kernel time sums kernel durations per captured step and rank, including recomputation and gradients. Active time is the union of kernel intervals across streams; the percentages divide interval unions by the observed GPU span or by active time and average over 16 ranks.}
\label{exp:expert-profile}
\begin{tabular}{@{}lrrr@{}}
\toprule
Routing policy & Kernel time (s) & Active / GPU span (\%) & NCCL overlap / active (\%) \\
\midrule
Null choices suppressed & 0.7231 & 13.91 & 75.74 \\
Null routing & 0.4142 & 8.17 & 77.68 \\
\bottomrule
\end{tabular}
\end{table}

\subsubsection{Scaling Model Size for End-to-End Gains}
\label{app:scaling-model-size}

\begin{figure}[tbp]
\centering
\includegraphics[width=\textwidth,
  alt={For every model, forcing all routes to null saves more latency than forcing half. As context grows from 32K to one million tokens, prefill time saved rises from near zero to about 1.7 seconds.}]{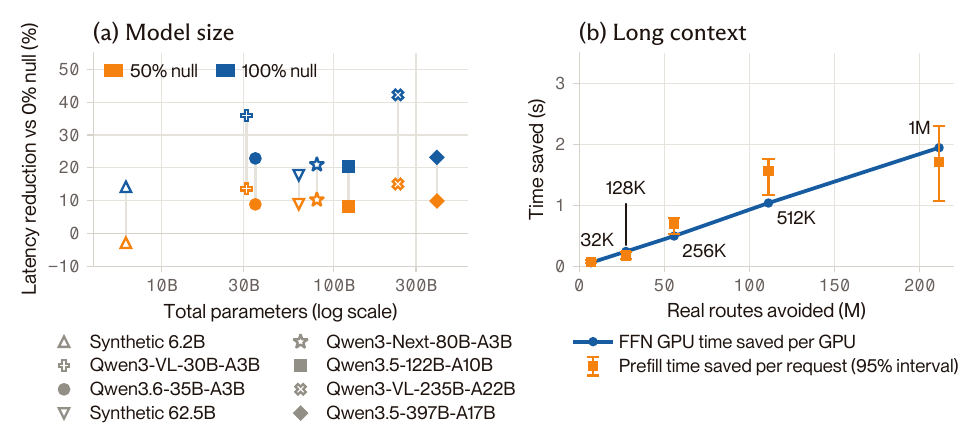}
\caption{Full-model serving. (a) Latency reduction against total parameters for 16K-token prompts when 50\% (orange) or 100\% (blue) of routes are forced to null, relative to 0\% null assignments. Filled marks indicate pretrained checkpoints and hollow marks indicate randomly initialized checkpoints (Table~\ref{tab:fixed-null}). (b) Savings of null routing over suppressed null choices for one video-question workload, against the number of routes avoided at different context lengths. The solid line shows saved FFN GPU time, and squares show the median prefill time the engine saves per request, with 95\% bootstrap intervals.}
\label{exp:full-model-serving}
\end{figure}

To measure our serving path end to end at different model sizes, we force the same fraction of routes to null (Figure~\ref{exp:full-model-serving}a) in several Qwen-family models and in two synthetic architectures of 6.2B and 62.5B parameters (Appendix~\ref{app:fixed-null}). The Qwen3-VL architectures, which have no shared expert, show the largest latency reductions. They save 13.6\% and 15.1\% at 50\% null and 36.0\% and 42.3\% at 100\%. Only the smallest synthetic model slows down. The other models show latency reductions across a range of sizes.

\begin{table}[!htbp]
\centering
\small
\caption{Full-model serving at forced null fractions: median request latency over 32 requests, for one prompt of 16,384 text tokens and one output token, and its reduction relative to 0\% null. Random-weight checkpoints are timed only. Parameters are nominal for pretrained models and counted for random-weight models. Qwen3-VL has no shared expert.}
\label{tab:fixed-null}
\begin{tabular}{@{}llrrrrrrrr@{}}
\toprule
 & & & & & \multicolumn{3}{c}{Median latency (ms)} & \multicolumn{2}{c}{Reduction (\%)} \\
\cmidrule(lr){6-8}\cmidrule(l){9-10}
Model & Weights & Params & $E$ & $K$ & 0\% & 50\% & 100\% & 50\% & 100\% \\
\midrule
Synthetic 6.2B & random & 6.2B & 256 & 8 & 56.2 & 57.8 & 48.2 & $-$2.8 & 14.2 \\
Qwen3-VL-30B-A3B & random & 31.1B & 128 & 8 & 138.3 & 119.5 & 88.5 & 13.6 & 36.0 \\
Qwen3.6-35B-A3B & pretrained & 35B & 256 & 8 & 131.7 & 120.1 & 101.6 & 8.9 & 22.9 \\
Synthetic 62.5B & random & 62.5B & 256 & 8 & 191.5 & 174.5 & 157.5 & 8.9 & 17.7 \\
Qwen3-Next-80B-A3B & random & 79.7B & 512 & 10 & 162.2 & 145.5 & 128.1 & 10.3 & 21.0 \\
Qwen3.5-122B-A10B & pretrained & 122B & 256 & 8 & 227.2 & 208.7 & 180.9 & 8.2 & 20.4 \\
Qwen3-VL-235B-A22B & random & 235.7B & 128 & 8 & 509.7 & 432.9 & 294.3 & 15.1 & 42.3 \\
Qwen3.5-397B-A17B & pretrained & 397B & 512 & 10 & 379.5 & 342.1 & 291.5 & 9.9 & 23.2 \\
\bottomrule
\end{tabular}
\end{table}

\subsubsection{Latency Breakdown}
\label{app:latency-breakdown}

We repeat each configuration of Qwen3.6-35B-A3B, Qwen3.5-122B-A10B and Qwen3.5-397B-A17B in the fixed-null-fraction study (Appendix~\ref{app:fixed-null}) in a separate pass, with GPU timing events around the MoE block and around the routed experts inside it (Table~\ref{tab:latency-breakdown}). We sum each duration across layers on each GPU and take the maximum across the eight GPUs. The routed experts cover quantization, dispatch, the expert GEMMs and the combine; the MoE block adds the router, the shared expert and the tensor-parallel reduction. The rest of the request includes attention, the dense layers and host work. Timing events add 0.2--3.6\% to the request time. With all real routes, routed experts take 22.9\% of the request in Qwen3.6-35B-A3B, 21.1\% in Qwen3.5-122B-A10B and 23.5\% in Qwen3.5-397B-A17B; with all routes null, they still take 2.5, 3.5 and 5.3\,ms. Across null fractions, the rest of the request changes by less than 0.5\,ms in Qwen3.6-35B-A3B and Qwen3.5-397B-A17B and by up to 5.9\,ms in Qwen3.5-122B-A10B.

\begin{table}[!htbp]
\centering
\small
\caption{Request latency and its parts at forced null fractions, in ms (median over 32 requests). \emph{Request}: without timing events. All other columns come from a separate pass with timing events: the \emph{timed} request, the \emph{MoE block}, the \emph{routed} experts inside it and the \emph{rest} of the timed request outside the MoE block. \emph{Share}: routed experts as a fraction of the timed request.}
\label{tab:latency-breakdown}
\begin{tabular}{@{}llrrrrrr@{}}
\toprule
Model & Null & Request & Timed & MoE block & Routed & Rest & Share \\
\midrule
Qwen3.6-35B-A3B & 0\% & 131.7 & 134.7 & 82.7 & 30.8 & 52.0 & 22.9\% \\
 & 50\% & 120.1 & 122.6 & 70.8 & 19.9 & 51.8 & 16.3\% \\
 & 100\% & 101.6 & 104.6 & 52.6 & 2.5 & 52.0 & 2.4\% \\
\midrule
Qwen3.5-122B-A10B & 0\% & 227.2 & 235.5 & 134.9 & 49.6 & 100.5 & 21.1\% \\
 & 50\% & 208.7 & 210.1 & 115.5 & 31.5 & 94.6 & 15.0\% \\
 & 100\% & 180.9 & 186.3 & 86.9 & 3.5 & 99.4 & 1.9\% \\
\midrule
Qwen3.5-397B-A17B & 0\% & 379.5 & 380.8 & 248.0 & 89.4 & 132.7 & 23.5\% \\
 & 50\% & 342.1 & 342.9 & 210.6 & 54.0 & 132.3 & 15.8\% \\
 & 100\% & 291.5 & 293.1 & 160.6 & 5.3 & 132.5 & 1.8\% \\
\bottomrule
\end{tabular}
\end{table}

\subsubsection{Full-Model Serving Throughput}
\label{app:serving-throughput}

We separate the effect of our MoE path from the routing policy by serving a null-routed model in FP8 at concurrency 16. Our implementation raises prompt throughput by 1.18\% over a modified vLLM baseline that maps null IDs to $-1$ in its expert map under the same null routing and 3.10\% relative to suppressed null routes. The null fraction depends on the input, from 16.0\% for text tokens to about 60\% for image and video tokens (Appendix~\ref{app:input-allocation}).

\subsubsection{Null Allocation by Input Type and Media Reuse}
\label{app:input-allocation}

Across a trace of 9,635 requests, the null fraction $q$ of prompt tokens is 16.0\% for text tokens, including the text of image and video prompts, 57.3\% for non-OCR image patches, 60.6\% for OCR image patches and 61.4\% for video frame patches. These are allocation measurements, not quality or latency estimates.

Null routing reduces expert work on image tokens but does not shorten vision encoding. When we ask different questions about the same five images (about 16K tokens), caching the image embeddings removes repeated encoding and raises the fraction of worker CUDA time saved by null routing from 2.9--3.1\% to 8.2--9.5\%.

\subsubsection{Long Context}
\label{app:long-context}

Absolute prefill savings grow with context length and the number of real routes avoided (Figure~\ref{exp:full-model-serving}b). We serve a video-question workload at five context targets from 32K to one million positions in BF16 with tensor parallelism over two H100s, and compare null routing with suppressed null choices. The FFN GPU time saved per GPU rises in proportion to the real routes avoided, at about 31\% of FFN time at every context.


\clearpage
\begin{thebibliography}{54}
\providecommand{\natexlab}[1]{#1}
\providecommand{\url}[1]{\texttt{#1}}
\expandafter\ifx\csname urlstyle\endcsname\relax
  \providecommand{\doi}[1]{doi: #1}\else
  \providecommand{\doi}{doi: \begingroup \urlstyle{rm}\Url}\fi

\bibitem[Clark et~al.(2022)Clark, de~las Casas, Guy, Mensch, Paganini,
  Hoffmann, Damoc, Hechtman, Cai, Borgeaud, van~den Driessche, Rutherford,
  Hennigan, Johnson, Cassirer, Jones, Buchatskaya, Budden, Sifre, Osindero,
  Vinyals, Ranzato, Rae, Elsen, Kavukcuoglu, and Simonyan]{clark2022unified}
Aidan Clark, Diego de~las Casas, Aurelia Guy, Arthur Mensch, Michela Paganini,
  Jordan Hoffmann, Bogdan Damoc, Blake Hechtman, Trevor Cai, Sebastian
  Borgeaud, George van~den Driessche, Eliza Rutherford, Tom Hennigan, Matthew
  Johnson, Albin Cassirer, Chris Jones, Elena Buchatskaya, David Budden,
  Laurent Sifre, Simon Osindero, Oriol Vinyals, Marc'Aurelio Ranzato, Jack Rae,
  Erich Elsen, Koray Kavukcuoglu, and Karen Simonyan.
\newblock Unified scaling laws for routed language models.
\newblock In \emph{Proceedings of the 39th International Conference on Machine
  Learning (ICML)}, pages 4057--4086, 2022.

\bibitem[Du et~al.(2022)Du, Huang, Dai, Tong, Lepikhin, Xu, Krikun, Zhou, Yu,
  Firat, Zoph, Fedus, Bosma, Zhou, Wang, Wang, Webster, Pellat, Robinson,
  Meier-Hellstern, Duke, Dixon, Zhang, Le, Wu, Chen, and Cui]{du2022glam}
Nan Du, Yanping Huang, Andrew~M. Dai, Simon Tong, Dmitry Lepikhin, Yuanzhong
  Xu, Maxim Krikun, Yanqi Zhou, Adams~Wei Yu, Orhan Firat, Barret Zoph, Liam
  Fedus, Maarten Bosma, Zongwei Zhou, Tao Wang, Emma Wang, Kellie Webster,
  Marie Pellat, Kevin Robinson, Kathleen Meier-Hellstern, Toju Duke, Lucas
  Dixon, Kun Zhang, Quoc Le, Yonghui Wu, Zhifeng Chen, and Claire Cui.
\newblock {GLaM}: Efficient scaling of language models with mixture-of-experts.
\newblock In \emph{Proceedings of the 39th International Conference on Machine
  Learning (ICML)}, pages 5547--5569, 2022.

\bibitem[Jiang et~al.(2024)Jiang, Sablayrolles, Roux, Mensch, Savary, Bamford,
  Chaplot, de~las Casas, et~al.]{jiang2024mixtral}
Albert~Q. Jiang, Alexandre Sablayrolles, Antoine Roux, Arthur Mensch, Blanche
  Savary, Chris Bamford, Devendra~Singh Chaplot, Diego de~las Casas, et~al.
\newblock Mixtral of experts.
\newblock \emph{arXiv preprint \href{https://arxiv.org/abs/2401.04088}{arXiv:2401.04088}}, 2024.

\bibitem[{DeepSeek-AI}(2024)]{deepseek2024v3}
{DeepSeek-AI}.
\newblock {DeepSeek-V3} technical report.
\newblock \emph{arXiv preprint \href{https://arxiv.org/abs/2412.19437}{arXiv:2412.19437}}, 2024.

\bibitem[{Qwen Team}(2026)]{qwen2026qwen35}
{Qwen Team}.
\newblock {Qwen3.5-35B-A3B}, February 2026.
\newblock URL \url{https://huggingface.co/Qwen/Qwen3.5-35B-A3B}.

\bibitem[Kilian et~al.(2026)Kilian, Mkrtchyan, Zettlemoyer, Shrivastava, and
  Aghajanyan]{kilian2026composing}
Maciej Kilian, Oleg Mkrtchyan, Luke Zettlemoyer, Akshat Shrivastava, and Armen
  Aghajanyan.
\newblock Improving {MoE} compute efficiency by composing weight and data
  sparsity.
\newblock \emph{arXiv preprint \href{https://arxiv.org/abs/2601.15370}{arXiv:2601.15370}}, 2026.

\bibitem[Zeng et~al.(2024)Zeng, Miao, Gao, Zhang, and Deng]{zeng2024adamoe}
Zihao Zeng, Yibo Miao, Hongcheng Gao, Hao Zhang, and Zhijie Deng.
\newblock {AdaMoE}: Token-adaptive routing with null experts for
  mixture-of-experts language models.
\newblock In \emph{Findings of the Association for Computational Linguistics:
  EMNLP 2024}, 2024.

\bibitem[{Meituan LongCat Team}(2025)]{longcat2025flash}
{Meituan LongCat Team}.
\newblock {LongCat-Flash} technical report.
\newblock \emph{arXiv preprint \href{https://arxiv.org/abs/2509.01322}{arXiv:2509.01322}}, 2025.

\bibitem[Guo et~al.(2025{\natexlab{a}})Guo, Mishra, Cheng, Stoica, and
  Dao]{guo2025sonicmoe}
Wentao Guo, Mayank Mishra, Xinle Cheng, Ion Stoica, and Tri Dao.
\newblock {SonicMoE}: Accelerating {MoE} with {IO} and tile-aware
  optimizations.
\newblock \emph{arXiv preprint \href{https://arxiv.org/abs/2512.14080}{arXiv:2512.14080}}, 2025{\natexlab{a}}.

\bibitem[Chen et~al.(2026)Chen, Li, Wang, and Wei]{chen2026moonep}
Yutian Chen, C.~Li, Y.~Wang, and M.~Wei.
\newblock {MoonEP}: A perfectly balanced expert parallelism library via dynamic
  redundant experts.
\newblock \url{https://github.com/MoonshotAI/MoonEP}, 2026.
\newblock Technical report, Moonshot AI.

\bibitem[Yan et~al.(2026)Yan, Bai, Yao, Liu, Liu, Liu, Li, Wu, Fan, Tao, Zhang,
  Wang, Xu, Chang, Chen, Li, Bai, Deng, Zheng, Korthikanti, Khattar, He,
  Govande, Lym, Zhu, Zhang, Yuan, Ren, Fu, Ma, Zhang, Shao, Wang, Rengasamy,
  Garg, Bhavani, Li, Zhou, Wu, Wei, Aithal, Andersch, Shoeybi, Yao, and
  Yang]{yan2026megatron}
Zijie Yan, Hongxiao Bai, Xin Yao, Dennis Liu, Tong Liu, Hongbin Liu, Pingtian
  Li, Evan Wu, Shiqing Fan, Li~Tao, Robin Zhang, Yuzhong Wang, Shifang Xu, Jack
  Chang, Xuwen Chen, Kunlun Li, Yan Bai, Gao Deng, Nan Zheng, Vijay~Anand
  Korthikanti, Abhinav Khattar, Ethan He, Soham Govande, Sangkug Lym, Zhongbo
  Zhu, Qi~Zhang, Haochen Yuan, Xiaowei Ren, Deyu Fu, Tailai Ma, Shunkang Zhang,
  Jiang Shao, Ray Wang, Vasudevan Rengasamy, Rachit Garg, Santosh Bhavani,
  Xipeng Li, Chandler Zhou, David Wu, Yingcan Wei, Ashwath Aithal, Michael
  Andersch, Mohammad Shoeybi, Jiajie Yao, and June Yang.
\newblock Scalable training of mixture-of-experts models with {Megatron Core}.
\newblock \emph{arXiv preprint \href{https://arxiv.org/abs/2603.07685}{arXiv:2603.07685}}, 2026.

\bibitem[Shazeer et~al.(2017)Shazeer, Mirhoseini, Maziarz, Davis, Le, Hinton,
  and Dean]{shazeer2017outrageously}
Noam Shazeer, Azalia Mirhoseini, Krzysztof Maziarz, Andy Davis, Quoc Le,
  Geoffrey Hinton, and Jeff Dean.
\newblock Outrageously large neural networks: The sparsely-gated
  mixture-of-experts layer.
\newblock In \emph{International Conference on Learning Representations
  (ICLR)}, 2017.

\bibitem[Fedus et~al.(2022)Fedus, Zoph, and Shazeer]{fedus2022switch}
William Fedus, Barret Zoph, and Noam Shazeer.
\newblock Switch transformers: Scaling to trillion parameter models with simple
  and efficient sparsity.
\newblock \emph{Journal of Machine Learning Research}, 23\penalty0
  (120):\penalty0 1--39, 2022.

\bibitem[Zoph et~al.(2022)Zoph, Bello, Kumar, Du, Huang, Dean, Shazeer, and
  Fedus]{zoph2022stmoe}
Barret Zoph, Irwan Bello, Sameer Kumar, Nan Du, Yanping Huang, Jeff Dean, Noam
  Shazeer, and William Fedus.
\newblock {ST-MoE}: Designing stable and transferable sparse expert models.
\newblock \emph{arXiv preprint \href{https://arxiv.org/abs/2202.08906}{arXiv:2202.08906}}, 2022.

\bibitem[Jin et~al.(2024)Jin, Zhu, Yuan, and Yan]{jin2024moepp}
Peng Jin, Bo~Zhu, Li~Yuan, and Shuicheng Yan.
\newblock {MoE++}: Accelerating mixture-of-experts methods with
  zero-computation experts.
\newblock \emph{arXiv preprint \href{https://arxiv.org/abs/2410.07348}{arXiv:2410.07348}}, 2024.

\bibitem[Huang et~al.(2024)Huang, An, Zhuang, Tao, Zhang, Jin, Xu, Chen, Huang,
  and Feng]{huang2024harder}
Quzhe Huang, Zhenwei An, Nan Zhuang, Mingxu Tao, Chen Zhang, Yang Jin, Kun Xu,
  Liwei Chen, Songfang Huang, and Yansong Feng.
\newblock Harder tasks need more experts: Dynamic routing in {MoE} models.
\newblock In \emph{Proceedings of the 62nd Annual Meeting of the Association
  for Computational Linguistics (ACL)}, 2024.

\bibitem[Wang et~al.(2025)Wang, Zhu, and Chen]{wang2025remoe}
Ziteng Wang, Jun Zhu, and Jianfei Chen.
\newblock {ReMoE}: Fully differentiable mixture-of-experts with {ReLU} routing.
\newblock In \emph{International Conference on Learning Representations
  (ICLR)}, 2025.

\bibitem[Komatsuzaki et~al.(2023)Komatsuzaki, Puigcerver, Lee-Thorp, Ruiz,
  Mustafa, Ainslie, Tay, Dehghani, and Houlsby]{komatsuzaki2023sparse}
Aran Komatsuzaki, Joan Puigcerver, James Lee-Thorp, Carlos~Riquelme Ruiz, Basil
  Mustafa, Joshua Ainslie, Yi~Tay, Mostafa Dehghani, and Neil Houlsby.
\newblock Sparse upcycling: Training mixture-of-experts from dense checkpoints.
\newblock In \emph{International Conference on Learning Representations
  (ICLR)}, 2023.

\bibitem[Nakamura et~al.(2025)Nakamura, Akiba, Fujii, Oda, Yokota, and
  Suzuki]{nakamura2025drop}
Taishi Nakamura, Takuya Akiba, Kazuki Fujii, Yusuke Oda, Rio Yokota, and Jun
  Suzuki.
\newblock Drop-upcycling: Training sparse mixture of experts with partial
  re-initialization.
\newblock In \emph{International Conference on Learning Representations
  (ICLR)}, 2025.

\bibitem[Chen et~al.(2016)Chen, Goodfellow, and Shlens]{chen2016net2net}
Tianqi Chen, Ian Goodfellow, and Jonathon Shlens.
\newblock {Net2Net}: Accelerating learning via knowledge transfer.
\newblock In \emph{International Conference on Learning Representations
  (ICLR)}, 2016.

\bibitem[He et~al.(2024)He, Khattar, Prenger, Korthikanti, Yan, Liu, Fan,
  Aithal, Shoeybi, and Catanzaro]{he2024upcycling}
Ethan He, Abhinav Khattar, Ryan Prenger, Vijay Korthikanti, Zijie Yan, Tong
  Liu, Shiqing Fan, Ashwath Aithal, Mohammad Shoeybi, and Bryan Catanzaro.
\newblock Upcycling large language models into mixture of experts.
\newblock \emph{arXiv preprint \href{https://arxiv.org/abs/2410.07524}{arXiv:2410.07524}}, 2024.

\bibitem[Dwivedi et~al.(2026)Dwivedi, Huang, Gupta, Jayarao, Varshney, and
  Yin]{dwivedi2026expert}
Chaitanya Dwivedi, Binxuan Huang, Himanshu Gupta, Pratik Jayarao, Neeraj
  Varshney, and Bing Yin.
\newblock Expert upcycling: Shifting the compute-efficient frontier of
  mixture-of-experts.
\newblock \emph{arXiv preprint \href{https://arxiv.org/abs/2604.19835}{arXiv:2604.19835}}, 2026.

\bibitem[Zhang et~al.(2022)Zhang, Lin, Liu, Li, Sun, and
  Zhou]{zhang2022moefication}
Zhengyan Zhang, Yankai Lin, Zhiyuan Liu, Peng Li, Maosong Sun, and Jie Zhou.
\newblock {MoEfication}: Transformer feed-forward layers are mixtures of
  experts.
\newblock In \emph{Findings of the Association for Computational Linguistics:
  ACL 2022}, 2022.

\bibitem[Ran et~al.(2025)Ran, Zhao, Wu, Zhu, Wu, Zhao, Yang, Sun, Zhang, and
  Li]{ran2025router}
Junfeng Ran, Guangxiang Zhao, Yuhan Wu, Dawei Zhu, Longyun Wu, Yikai Zhao, Tong
  Yang, Lin Sun, Xiangzheng Zhang, and Sujian Li.
\newblock Router upcycling: Leveraging mixture-of-routers in mixture-of-experts
  upcycling.
\newblock \emph{arXiv preprint \href{https://arxiv.org/abs/2509.00679}{arXiv:2509.00679}}, 2025.

\bibitem[Hui et~al.(2024)Hui, Zhang, Wang, Sun, Wu, and Su]{hui2024upit}
Tingfeng Hui, Zhenyu Zhang, Shuohuan Wang, Yu~Sun, Hua Wu, and Sen Su.
\newblock Upcycling instruction tuning from dense to mixture-of-experts via
  parameter merging.
\newblock \emph{arXiv preprint \href{https://arxiv.org/abs/2410.01610}{arXiv:2410.01610}}, 2024.

\bibitem[Szatkowski et~al.(2024)Szatkowski, W{\'o}jcik, Pi{\'o}rczy{\'n}ski,
  and Scardapane]{szatkowski2024d2dmoe}
Filip Szatkowski, Bartosz W{\'o}jcik, Miko{\l}aj Pi{\'o}rczy{\'n}ski, and
  Simone Scardapane.
\newblock Exploiting activation sparsity with dense to dynamic-k
  mixture-of-experts conversion.
\newblock In \emph{Advances in Neural Information Processing Systems
  (NeurIPS)}, 2024.

\bibitem[Chu et~al.(2026)Chu, Ahn, Song, Kim, Lee, and Han]{chu2026cluster}
Sanghyeok Chu, Pyunghwan Ahn, Gwangmo Song, SeungHwan Kim, Honglak Lee, and
  Bohyung Han.
\newblock Enhancing mixture-of-experts specialization via cluster-aware
  upcycling.
\newblock \emph{arXiv preprint \href{https://arxiv.org/abs/2604.13508}{arXiv:2604.13508}}, 2026.

\bibitem[Williams et~al.(2009)Williams, Waterman, and
  Patterson]{williams2009roofline}
Samuel Williams, Andrew Waterman, and David Patterson.
\newblock Roofline: An insightful visual performance model for multicore
  architectures.
\newblock \emph{Communications of the ACM}, 52\penalty0 (4):\penalty0 65--76,
  2009.

\bibitem[Tan et~al.(2024)Tan, Shen, Panda, and Courville]{tan2024scattermoe}
Shawn Tan, Yikang Shen, Rameswar Panda, and Aaron Courville.
\newblock Scattered mixture-of-experts implementation.
\newblock \emph{arXiv preprint \href{https://arxiv.org/abs/2403.08245}{arXiv:2403.08245}}, 2024.

\bibitem[{NVIDIA}(2026{\natexlab{a}})]{nvidia2026cudagraphs}
{NVIDIA}.
\newblock {CUDA} programming guide, section 4.2: {CUDA} graphs.
\newblock
  \url{https://docs.nvidia.com/cuda/cuda-programming-guide/04-special-topics/cuda-graphs.html},
  2026{\natexlab{a}}.

\bibitem[{PyTorch Contributors}(2026)]{pytorch2026cudagraphs}
{PyTorch Contributors}.
\newblock {CUDA} semantics: {CUDA} graphs.
\newblock \url{https://docs.pytorch.org/docs/2.15/notes/cuda.html#cuda-graphs},
  2026.

\bibitem[Lepikhin et~al.(2021)Lepikhin, Lee, Xu, Chen, Firat, Huang, Krikun,
  Shazeer, and Chen]{lepikhin2021gshard}
Dmitry Lepikhin, HyoukJoong Lee, Yuanzhong Xu, Dehao Chen, Orhan Firat, Yanping
  Huang, Maxim Krikun, Noam Shazeer, and Zhifeng Chen.
\newblock {GShard}: Scaling giant models with conditional computation and
  automatic sharding.
\newblock In \emph{International Conference on Learning Representations
  (ICLR)}, 2021.

\bibitem[Zhao et~al.(2025{\natexlab{a}})Zhao, Zhou, Zhang, Deng, Xu, Liu, Yu,
  Li, and Zhao]{zhao2025deepep}
Chenggang Zhao, Shangyan Zhou, Liyue Zhang, Chengqi Deng, Zhean Xu, Yuxuan Liu,
  Kuai Yu, Jiashi Li, and Liang Zhao.
\newblock {DeepEP}: An efficient expert-parallel communication library.
\newblock \url{https://github.com/deepseek-ai/DeepEP}, 2025{\natexlab{a}}.

\bibitem[{Kimi Team}(2026)]{kimi2026k3}
{Kimi Team}.
\newblock {Kimi K3}: Open frontier intelligence.
\newblock \emph{arXiv preprint \href{https://arxiv.org/abs/2607.24653}{arXiv:2607.24653}}, 2026.

\bibitem[Kwon et~al.(2023)Kwon, Li, Zhuang, Sheng, Zheng, Yu, Gonzalez, Zhang,
  and Stoica]{kwon2023vllm}
Woosuk Kwon, Zhuohan Li, Siyuan Zhuang, Ying Sheng, Lianmin Zheng, Cody~Hao Yu,
  Joseph~E. Gonzalez, Hao Zhang, and Ion Stoica.
\newblock Efficient memory management for large language model serving with
  {PagedAttention}.
\newblock In \emph{Proceedings of the 29th Symposium on Operating Systems
  Principles (SOSP)}, 2023.

\bibitem[Tillet et~al.(2019)Tillet, Kung, and Cox]{tillet2019triton}
Philippe Tillet, H.~T. Kung, and David Cox.
\newblock Triton: An intermediate language and compiler for tiled neural
  network computations.
\newblock In \emph{Proceedings of the 3rd ACM SIGPLAN International Workshop on
  Machine Learning and Programming Languages (MAPL)}, pages 10--19, 2019.

\bibitem[Zhao et~al.(2025{\natexlab{b}})Zhao, Zhao, Li, and
  Xu]{zhao2025deepgemm}
Chenggang Zhao, Liang Zhao, Jiashi Li, and Zhean Xu.
\newblock {DeepGEMM}: Clean and efficient {FP8} {GEMM} kernels with
  fine-grained scaling.
\newblock \url{https://github.com/deepseek-ai/DeepGEMM}, 2025{\natexlab{b}}.

\bibitem[Li et~al.(2023)Li, Su, Yang, Jiang, Wang, and
  Xu]{li2023adaptivegating}
Jiamin Li, Qiang Su, Yitao Yang, Yimin Jiang, Cong Wang, and Hong Xu.
\newblock Adaptive gating in mixture-of-experts based language models.
\newblock In \emph{Proceedings of the 2023 Conference on Empirical Methods in
  Natural Language Processing (EMNLP)}, pages 3577--3587, 2023.

\bibitem[Guo et~al.(2025{\natexlab{b}})Guo, Cheng, Tang, Tu, and
  Lin]{guo2025dynmoe}
Yongxin Guo, Zhenglin Cheng, Xiaoying Tang, Zhaopeng Tu, and Tao Lin.
\newblock Dynamic mixture of experts: An auto-tuning approach for efficient
  transformer models.
\newblock In \emph{International Conference on Learning Representations
  (ICLR)}, 2025{\natexlab{b}}.

\bibitem[Sun et~al.(2026)Sun, Liu, Wu, and Sun]{sun2026expertthreshold}
Hanchi Sun, Yixin Liu, Yonghui Wu, and Lichao Sun.
\newblock Expert threshold routing for autoregressive language modeling with
  dynamic computation allocation and load balancing.
\newblock \emph{arXiv preprint \href{https://arxiv.org/abs/2603.11535}{arXiv:2603.11535}}, 2026.

\bibitem[Wang et~al.(2024{\natexlab{a}})Wang, Gao, Zhao, Sun, and
  Dai]{wang2024auxfree}
Lean Wang, Huazuo Gao, Chenggang Zhao, Xu~Sun, and Damai Dai.
\newblock Auxiliary-loss-free load balancing strategy for mixture-of-experts.
\newblock \emph{arXiv preprint \href{https://arxiv.org/abs/2408.15664}{arXiv:2408.15664}}, 2024{\natexlab{a}}.

\bibitem[Yan et~al.(2025)Yan, Bin, Zhang, Wang, and Lin]{yan2025tcmoe}
Shen Yan, Xingyan Bin, Sijun Zhang, Yisen Wang, and Zhouchen Lin.
\newblock {TC-MoE}: Augmenting mixture of experts with ternary expert choice.
\newblock In \emph{International Conference on Learning Representations
  (ICLR)}, 2025.

\bibitem[Zhou et~al.(2022)Zhou, Lei, Liu, Du, Huang, Zhao, Dai, Chen, Le, and
  Laudon]{zhou2022expertchoice}
Yanqi Zhou, Tao Lei, Hanxiao Liu, Nan Du, Yanping Huang, Vincent Zhao, Andrew
  Dai, Zhifeng Chen, Quoc Le, and James Laudon.
\newblock Mixture-of-experts with expert choice routing.
\newblock In \emph{Advances in Neural Information Processing Systems
  (NeurIPS)}, 2022.

\bibitem[Yang et~al.(2024)Yang, Qi, Gu, Wang, Gao, and Xu]{yang2024xmoe}
Yuanhang Yang, Shiyi Qi, Wenchao Gu, Chaozheng Wang, Cuiyun Gao, and Zenglin
  Xu.
\newblock {XMoE}: Sparse models with fine-grained and adaptive expert
  selection.
\newblock In \emph{Findings of the Association for Computational Linguistics:
  ACL 2024}, 2024.

\bibitem[Wang et~al.(2024{\natexlab{b}})Wang, Sun, Xie, Li, Zhu, Yang, Zhao,
  Han, Kang, Wang, Okazaki, and Xu]{wang2024hmoe}
An~Wang, Xingwu Sun, Ruobing Xie, Shuaipeng Li, Jiaqi Zhu, Zhen Yang, Pinxue
  Zhao, J.~N. Han, Zhanhui Kang, Di~Wang, Naoaki Okazaki, and Cheng-zhong Xu.
\newblock {HMoE}: Heterogeneous mixture of experts for language modeling.
\newblock \emph{arXiv preprint \href{https://arxiv.org/abs/2408.10681}{arXiv:2408.10681}}, 2024{\natexlab{b}}.

\bibitem[Jin et~al.(2026)Jin, Peng, Xiang, Zhang, Yuan, Hasan, Dibua, Gong,
  Kang, and Metaxas]{jin2026dtopp}
Can Jin, Hongwu Peng, Mingcan Xiang, Qixin Zhang, Xiangchi Yuan, Amit Hasan,
  Ohi Dibua, Yifan Gong, Yan Kang, and Dimitris~N. Metaxas.
\newblock {DTop-p} {MoE}: Sparsity-controlled dynamic top-p {MoE} for
  foundation model pre-training.
\newblock In \emph{International Conference on Machine Learning (ICML)}, 2026.

\bibitem[Raposo et~al.(2024)Raposo, Ritter, Richards, Lillicrap, Humphreys, and
  Santoro]{raposo2024mod}
David Raposo, Sam Ritter, Blake Richards, Timothy Lillicrap, Peter~Conway
  Humphreys, and Adam Santoro.
\newblock Mixture-of-depths: Dynamically allocating compute in
  transformer-based language models.
\newblock \emph{arXiv preprint \href{https://arxiv.org/abs/2404.02258}{arXiv:2404.02258}}, 2024.

\bibitem[Qiu et~al.(2025)Qiu, Huang, Zheng, Wen, Wang, Men, Titov, Liu, Zhou,
  and Lin]{qiu2025demons}
Zihan Qiu, Zeyu Huang, Bo~Zheng, Kaiyue Wen, Zekun Wang, Rui Men, Ivan Titov,
  Dayiheng Liu, Jingren Zhou, and Junyang Lin.
\newblock Demons in the detail: On implementing load balancing loss for
  training specialized mixture-of-expert models.
\newblock In \emph{Proceedings of the 63rd Annual Meeting of the Association
  for Computational Linguistics (ACL)}, 2025.

\bibitem[Tao et~al.(2026)Tao, Bhagia, Groeneveld, Walsh, Romero, Samaga,
  Morrison, Beltagy, Anderson, Smith, and Hajishirzi]{tao2026olmocore}
Tianhua Tao, Akshita Bhagia, Dirk Groeneveld, Pete Walsh, Tyler Romero, Yashas
  Samaga, Jacob Morrison, Iz~Beltagy, Taira Anderson, Noah~A. Smith, and
  Hannaneh Hajishirzi.
\newblock Supercharging {Olmo-core} for efficient and scalable {MoE} training.
\newblock \emph{arXiv preprint \href{https://arxiv.org/abs/2611.18956}{arXiv:2611.18956}}, 2026.

\bibitem[Merrill and Grimshaw(2011)]{merrill2011radix}
Duane Merrill and Andrew Grimshaw.
\newblock High performance and scalable radix sorting: A case study of
  implementing dynamic parallelism for {GPU} computing.
\newblock \emph{Parallel Processing Letters}, 21\penalty0 (2):\penalty0
  245--272, 2011.

\bibitem[{NVIDIA}(2026{\natexlab{b}})]{nvidia2026bestpractices}
{NVIDIA}.
\newblock {CUDA C++} best practices guide: Effective bandwidth calculation.
\newblock
  \url{https://docs.nvidia.com/cuda/cuda-c-best-practices-guide/index.html#effective-bandwidth-calculation},
  2026{\natexlab{b}}.

\bibitem[Micikevicius et~al.(2022)Micikevicius, Stosic, Burgess, Cornea, Dubey,
  Grisenthwaite, Ha, Heinecke, Judd, Kamalu, Mellempudi, Oberman, Shoeybi, Siu,
  and Wu]{micikevicius2022fp8}
Paulius Micikevicius, Dusan Stosic, Neil Burgess, Marius Cornea, Pradeep Dubey,
  Richard Grisenthwaite, Sangwon Ha, Alexander Heinecke, Patrick Judd, John
  Kamalu, Naveen Mellempudi, Stuart Oberman, Mohammad Shoeybi, Michael Siu, and
  Hao Wu.
\newblock {FP8} formats for deep learning.
\newblock \emph{arXiv preprint \href{https://arxiv.org/abs/2209.05433}{arXiv:2209.05433}}, 2022.

\bibitem[{NVIDIA}(2026{\natexlab{c}})]{nvidia2026h100}
{NVIDIA}.
\newblock {NVIDIA H100 Tensor Core GPU}: Specifications.
\newblock \url{https://www.nvidia.com/en-us/data-center/h100/},
  2026{\natexlab{c}}.

\bibitem[Spector et~al.(2025)Spector, Juravsky, Sul, Dugan, Lim, Fu, Arora, and
  R{\'e}]{spector2025bubbles}
Benjamin Spector, Jordan Juravsky, Stuart Sul, Owen Dugan, Dylan Lim, Dan Fu,
  Simran Arora, and Chris R{\'e}.
\newblock Look ma, no bubbles! designing a low-latency megakernel for
  {Llama-1B}.
\newblock Hazy Research, Stanford University.
  \url{https://hazyresearch.stanford.edu/blog/2025-05-27-no-bubbles}, 2025.

\end{thebibliography}
\end{document}